%% file: main.tex
\documentclass[letterpaper]{article}
\usepackage[preprint]{aaai2027}
\usepackage[hyphens]{url}
\usepackage{graphicx}
\usepackage{natbib}
\usepackage{caption}
\usepackage{algorithm}
\usepackage{algorithmic}
\usepackage{amsmath}
\usepackage{amssymb}
\usepackage{booktabs}
\usepackage{xspace,tabularx,multirow}
\usepackage{makecell}
\usepackage{bbold}
\usepackage{enumitem}
\usepackage{pifont}
\usepackage[noabbrev]{cleveref}
\usepackage{newfloat}
\usepackage{listings}
\DeclareCaptionStyle{ruled}{labelfont=normalfont,labelsep=colon,strut=off}
\floatstyle{ruled}
\newfloat{listing}{tb}{lst}{}
\floatname{listing}{Listing}
\input{tex/macro}

\title{Not Intruders, but Over-Amplified Directions: Rethinking Forgetting in LoRA and Full Fine-Tuning}

\author{
Rongguang Liang,
Renchi Yang\corresponding
}
\affiliations{
Hong Kong Baptist University, Hong Kong, China\\
rgliang@comp.hkbu.edu.hk, renchi@hkbu.edu.hk
}

\begin{document}

\maketitle
\pagestyle{plain}
\thispagestyle{plain}

\begin{abstract}
Fine-tuning {\em pretrained language models} can degrade capabilities acquired during pretraining under both full fine-tuning and LoRA, commonly known as forgetting.
Recent work mitigates LoRA-induced forgetting by identifying and shrinking \emph{intruder dimensions}, which implicitly reduces the magnitude of the model update.
Our empirical study reveals that globally scaling the update towards the pretrained weights substantially reduces pretraining loss (i.e., mitigates forgetting) for both LoRA and full fine-tuning.
We explain this effect through local loss geometry: around the fine-tuned solution, a small retraction reduces pretraining loss to first order, while second-order curvature makes a substantial contribution to the corresponding increase in downstream-task loss.
This analysis further reveals that update directions differ substantially in their recovery-cost trade-offs. We call directions whose retraction provides large first-order pretraining-loss recovery with little increase in downstream-task loss \emph{over-amplified directions} (OADs). 
A decomposition of first-order directional recovery reveals a term proportional to direction energy, motivating our energy-based proxy for selecting approximate OADs using only the pretrained and fine-tuned model weights.
Our experiments covering four fine-tuning tasks exhibit that our energy-based OAD selection for both LoRA and full fine-tuning can improve upon global scaling at matched task cost across 16 RoBERTa settings and matches or exceeds every baseline in most settings among edits that reduce validation accuracy by at most $0.5\%$.
\end{abstract}

\input{tex/introduction}
\input{tex/relatedwork}
\input{tex/preliminary}
\input{tex/method}
\input{tex/experiments}
\input{tex/discussion}

\section{Conclusion}
This work studies why retracting a fine-tuning update mitigates forgetting and which update directions should be retracted. We first show that global scaling achieves greater pretraining recovery than intruder scaling at matched accuracy and remains effective for full fine-tuning, where intruders are rare. Our local loss analysis explains this by first-order pretraining recovery and a substantial second-order curvature contribution to the downstream-task loss increase, motivating OADs. We then propose energy-based OAD selection, a simple but effective method that targets directions with favorable recovery-cost trade-offs. It outperforms global scaling at matched task cost in all 16 RoBERTa settings and improves benchmark retention in 4 LLaMA settings.

\bibliography{references}

\clearpage
\input{tex/appendix}

\end{document}

%% file: tex/macro.tex
\makeatletter
\newcommand*\bigcdot{\mathpalette\bigcdot@{.5}}
\newcommand*\bigcdot@[2]{\mathbin{\vcenter{\hbox{\scalebox{#2}{$\m@th#1\bullet$}}}}}
\makeatother

\newcommand{\stitle}[1]{\vspace*{0.5em}\noindent{\bf #1.\/}}

\newcommand{\WM}{\mathbf{W}\xspace}
\newcommand{\WMO}{\mathbf{W}^{0}\xspace}
\newcommand{\WMN}{\mathbf{W}^\prime\xspace}

\newcommand{\AM}{\mathbf{A}\xspace}
\newcommand{\BM}{\mathbf{B}\xspace}

\newcommand{\uvec}{\vec{\mathbf{u}}\xspace}
\newcommand{\vvec}{\vec{\mathbf{v}}\xspace}

\newcommand{\DeltaM}{\boldsymbol{\Delta}\xspace}

\newcommand{\SigM}{\boldsymbol{\Sigma}\xspace}

\newcommand{\DM}{\mathbf{D}\xspace}

\newtheorem{definition}{Definition}

\newcommand{\PM}{\mathbf{P}\xspace}

\newcommand{\YM}{\mathbf{Y}\xspace}
\newcommand{\XM}{\mathbf{X}\xspace}

\newcommand{\UM}{\mathbf{U}\xspace}
\newcommand{\VM}{\mathbf{V}\xspace}

\newcommand{\RM}{\mathbf{R}\xspace}

\def\addlegendimage{\csname pgfplots@addlegendimage\endcsname}

\makeatletter
\newcommand\footnoteref[1]{\protected@xdef\@thefnmark{\ref{#1}}\@footnotemark}
\makeatother

\let\oldnl\nl
\newcommand{\nonl}{\renewcommand{\nl}{\let\nl\oldnl}}

\definecolor{myred}{HTML}{fd7f6f}
\definecolor{myred_new}{HTML}{D8D8D8}
\definecolor{myred_new2}{HTML}{D7191C}
\definecolor{myblue}{HTML}{7eb0d5}
\definecolor{mygreen}{HTML}{b2e061}
\definecolor{mypurple}{HTML}{bd7ebe}
\definecolor{myorange}{HTML}{ffb55a}
\definecolor{myyellow}{HTML}{ffee65}
\definecolor{mypurple2}{HTML}{beb9db}
\definecolor{mypink}{HTML}{fdcce5}
\definecolor{mycyan}{HTML}{8bd3c7}

\definecolor{myblue2}{HTML}{115f9a}
\definecolor{myred2}{HTML}{c23728}

\crefname{equation}{Eq.}{Eq.}
\Crefname{equation}{Eq.}{Eq.}

%% file: tex/introduction.tex
\section{Introduction}

Fine-tuning adapts a {\em pretrained language model} (PLM) to a downstream task, either by updating all parameters or through parameter-efficient methods such as {\em Low-Rank Adaptation} (LoRA) \citep{hu2022lora}. 
Both full fine-tuning and LoRA can induce catastrophic {\em forgetting} of base-model capabilities, observable as degraded performance outside the fine-tuning task \citep{biderman2024lora}.
In response, considerable efforts have been made towards partially mitigating this degradation without retraining but through a post-hoc editing of weight update $\DeltaM$. 
Examples include interpolating between pretrained and fine-tuned models~\citep{ilharco2023task,wortsman2022wiseft}, pruning update coordinates~\citep{huang2025fapm}, modifying singular components of the tuned weights or the update \citep{abro2026spectral,shuttleworth2024lora}, and many others.
Despite being empirically effective, these works provide limited mechanistic insight into why their post-hoc editing strategies can mitigate forgetting while largely preserving downstream performance.

Among these efforts, \citet{shuttleworth2024lora} offer a structural
analysis of LoRA-induced forgetting based on the notion of \emph{intruder dimensions}.
Specifically, they define intruder dimensions as high-ranking singular components of the fine-tuned weights that have low similarity with the pretrained singular basis, and show that such components arise frequently under LoRA but rarely under full fine-tuning. 
They further demonstrate that these intruder dimensions localize harmful changes contributing causally to forgetting: shrinking them substantially reduces pretraining loss without causing notable drop in downstream performance. 

Although shrinking intruder dimensions is empirically effective, this intervention also reduces the magnitude of the fine-tuning change.
To disentangle the effects, we conduct a preliminary empirical study that compares the intruder-only shrinking with scaling down of the entire $\DeltaM$ after LoRA or full fine-tuning.
Surprisingly, such a global scaling trick proves to be a strong baseline. 
Particularly, on MNLI with LoRA ($r=4$), global scaling achieves $94\%$ more pretraining loss recovery than that by intruder dimensions under the same validation accuracy drop limit.
More importantly, the global scaling strategy also reduces forgetting after {\em full} fine-tuning, where few or no intruder dimensions can be observed as per \citet{shuttleworth2024lora}.
These findings suggest that explicit intruder identification is neither required nor consistently superior for mitigating forgetting. 
Instead, both global and partial scaling (e.g., intruder scaling) may benefit from a more general effect of retracting fine-tuning-induced changes in both LoRA and full fine-tuning. 
This therefore raises two fundamental questions: why can such post-hoc scaling tricks recover pretraining behavior while largely preserving fine-tuning task performance, and which directions of the update should be retracted preferentially?

This paper addresses the above questions through the following contributions:
\begin{itemize}[leftmargin=1.4em]
\item 
Theoretically, we formulate the post-hoc scaling as a
retraction of the fine-tuning-induced weight update and analyze its effect using Taylor expansions around the fine-tuned parameters. 
The analysis identifies conditions under which a small retraction reduces pretraining loss at first order while second-order effects contribute substantially to the downstream-task loss increase, and extends this result to individual update directions.

\item 
Methodologically, we decompose each weight-matrix update using {\em singular value decomposition} (SVD) and characterize \emph{over-amplified directions}, whose reduction improves pretraining loss recovery with little increase in downstream-task loss. A decomposition of directional recovery contains a self-curvature term weighted by direction energy.
Together with the observed association between energy and
recovery, this motivates an energy-based proxy for approximately identifying OADs using only the pretrained and fine-tuned weights.
\item Empirically, we provide evidence consistent with the local loss geometry predicted by our Taylor analysis and evaluate our OAD selection across LoRA and full fine-tuning.
Across 16 RoBERTa settings spanning four tasks and three LoRA ranks, our energy-based OAD selection improves over global scaling at matched increases in downstream-task training loss in every setting.
It matches or exceeds every baseline in pretraining-loss recovery in 13 of the 16 settings among edits that reduce validation accuracy by at most $0.5\%$, and improves benchmark retention over the fine-tuned model in four evaluated decoder settings with LLaMA models.
\end{itemize}

%% file: tex/relatedwork.tex
\section{Related Work}

\subsection{LoRA and Full Fine-Tuning}

Full fine-tuning updates pretrained weights directly, whereas LoRA keeps the pretrained matrices fixed and learns low-rank updates for selected matrices \citep{devlin2019bert,liu2019roberta,hu2022lora}. Related variants reallocate rank across matrices (AdaLoRA; \citealp{zhang2023adalora}), change rank-dependent scaling (rsLoRA; \citealp{kalajdzievski2023rslora}), decompose weights into magnitude and direction (DoRA; \citealp{liu2024dora}), use separate learning rates for the two LoRA factors (LoRA+; \citealp{hayou2024loraplus}), or learn scaling vectors for frozen random matrices shared across layers (VeRA; \citealp{kopiczko2024vera}).

Comparisons of LoRA and full fine-tuning have examined both task performance and forgetting. In code and mathematics experiments, \citet{biderman2024lora} find that LoRA generally performs worse on the fine-tuning task but causes less forgetting on other tasks, while full fine-tuning learns much higher-rank updates. \citet{shuttleworth2024lora} identify intruder dimensions among the top singular directions of LoRA-tuned weights and show that reducing their singular values can reduce forgetting with little loss in task performance. \citet{si2026tsd} define task-specific directions using relative changes along pretrained singular directions and use them to guide LoRA training. These studies motivate direction-based analyses of fine-tuning.

\subsection{Forgetting by Fine-Tuning}

Catastrophic forgetting is a decline in performance on previously learned tasks after training on new data or tasks \citep{mccloskey1989catastrophic}. Methods that reduce forgetting during training may store earlier examples for rehearsal or gradient constraints \citep{rebuffi2017icarl,lopezpaz2017gem}, allocate different parameters to different tasks \citep{rusu2016progressive,mallya2018packnet}, or penalize changes to parameters important for earlier tasks \citep{kirkpatrick2017ewc}. These methods require access to the training process.

For language models, \citet{kalajdzievski2024scaling} relates forgetting under LoRA to fine-tuning loss, the number of trainable parameters, and the number of update steps. \citet{zheng2025spurious} argue that some rapid drops in earlier-task performance reflect disrupted task alignment rather than loss of the underlying knowledge, and show that such performance can be recovered with brief retraining. Post-hoc editing instead modifies the model after fine-tuning is complete.

\subsection{Post-Hoc Editing of Fine-Tuning Updates}

Several methods modify weights after fine-tuning. WiSE-FT interpolates between zero-shot and fine-tuned models to improve robustness under distribution shift \citep{wortsman2022wiseft}. Task Arithmetic treats the difference between fine-tuned and pretrained weights as a task vector that can be scaled or combined with other task vectors \citep{ilharco2023task}. LM-Cocktail similarly interpolates pretrained and fine-tuned language models to preserve general capabilities \citep{xiao2024lmcocktail}. Interpolation has also been used to reduce safety degradation after downstream fine-tuning \citep{farn2024safeguard}. Beyond uniform scaling, LiNeS scales task-vector updates linearly across network layers \citep{wang2025lines}.

Other methods edit selected parts of an update. FAPM ranks individual entries using a score that combines absolute update magnitude with change relative to the pretrained weight \citep{huang2025fapm}. TIES and DARE filter task-vector entries for model merging \citep{yadav2023ties,yu2024dare}. Neural Parameter Search identifies, prunes, and rescales low-rank task-vector subspaces \citep{du2025nps}. Spectral Unforgetting removes singular components below a Donoho--Gavish threshold; we call this hard-threshold version DG-hard in the experiments \citep{abro2026spectral,gavish2014optimal}. For our study, these methods provide comparisons at the level of the whole update, network layers, individual entries, and singular components.

%% file: tex/preliminary.tex
\section{Preliminaries}

This section introduces the background on full fine-tuning, LoRA, forgetting, and intruder dimensions used throughout the paper, and conducts a preliminary empirical analysis.

\subsection{Fine-Tuning, LoRA, and Forgetting}
\label{sec:prelim-ft}

\stitle{Fine-tuning}
First, we write $\mathcal{M}$ for the set of weight matrices included in the adaptation and apply the same definitions to every $\ell\in\mathcal{M}$.
For each $\ell\in \mathcal{M}$, we denote by $\WMO_\ell\in\mathbb{R}^{n\times d}$ the pretrained
weight matrix and by $\WM_\ell$ its value after fine-tuning, i.e., tuned weight matrix, on a downstream task. Fine-tuning yields
\begin{equation}
\WM_\ell = \WMO_\ell + \DeltaM_\ell,
\label{eq:update}
\end{equation}
where $\DeltaM_\ell$ denotes the fine-tuning weight update.
Full fine-tuning directly optimizes all pretrained parameters in $\mathcal{M}$ on the downstream-task loss \citep{devlin2019bert,liu2019roberta}. 
Its update $\DeltaM_\ell$ is not explicitly rank-constrained.
For notational ease, we drop the subscript $\ell$ in the remainder of this paper.

\stitle{LoRA}
LoRA keeps $\WMO$ fixed and represents the update as a product of two rank-$r$ ($r\ll\min(n,d)$) matrices \citep{hu2022lora}: $\DeltaM=\frac{\alpha}{r}\BM\AM$,
where $\BM\in\mathbb{R}^{n\times r}$ and $\AM\in\mathbb{R}^{r\times d}$ are trainable {\em low-rank factors}, and $\alpha/r$ is the scaling coefficient. 
Standard LoRA initializes $\AM$ randomly and $\BM$ at zero, ensuring
that $\DeltaM=\mathbf{0}$ at initialization, and then jointly optimizes the two factors.
After training, this low-rank update can be merged into the pretrained matrix, resulting in $\WM=\WMO+\DeltaM$ as in Eq.~\eqref{eq:update}. 

\stitle{Forgetting}
Forgetting denotes a decline in performance on previously learned tasks or data distributions after a model is trained on new data; severe declines are commonly referred to as \emph{catastrophic forgetting}~\citep{mccloskey1989catastrophic}.
Particularly, in this paper, we quantify the degradation on the pretraining distribution by the increase in pretraining loss relative to the pretrained model $\WMO$, which we call the {\em pretraining-loss increase}:
\begin{equation}
F_{\mathrm{pre}}(\WM) = P(\WM)-P(\WMO),
\label{eq:forgetting}
\end{equation}
A positive value indicates degraded pretraining behavior, whereas negative values indicate improvement.

Specifically, $P(\WM)$ denotes the mean loss on a fixed evaluation cache $\mathcal{C}$, called {\em pretraining pseudo-loss} (PPLoss).
For masked language models, we estimate $P$ using mean negative pseudo-log-likelihood \citep{salazar2020masked}, following its use as a measure of pretraining-distribution degradation by
\citet{shuttleworth2024lora}.
Given a fixed
set $\mathcal{S}(x)$ of evaluated token positions in each text $x$,
\begin{small}
\begin{equation}
P(\WM)
=
\mathbb{E}_{x\sim\mathcal{C}}
\left[
\frac{1}{|\mathcal{S}(x)|}
\sum_{t\in\mathcal{S}(x)}
-\log p_{\WM}(x_t\mid x_{\setminus t})
\right],
\label{eq:pseudo-loss}
\end{equation}
\end{small}
where $x_{\setminus t}$ denotes the text with position $t$ masked.

\subsection{Intruder Dimensions}
\label{sec:intruder-dim}

\citet{shuttleworth2024lora} define {\em intruder dimensions} by comparing the left singular vectors of a pretrained weight matrix $\WMO$ with those of the tuned matrix $\WM$. More concretely, we compute their full SVDs as
\begin{equation}
\WMO=\UM^0\SigM^0\VM^{0\top},
\quad
\WM=\UM\SigM\VM^{\top},
\label{eq:weight-svds}
\end{equation}
where the diagonal entries of $\SigM^0$ and $\SigM$ are the pretrained and tuned singular values sorted in a descending order. 
For each of the top-$k$ ($k\le \min(n,d)$, typically $10$) singular directions of $\WM$, its
maximum similarity to any singular direction of $\WMO$ is measured by
\begin{equation}
c_i=\max_{1\le j\le \min(n,d)}{
\left|\uvec_{i}^{\top}\uvec_{ j}^0\right|}, \quad i\in\{1,\ldots,k\}.
\label{eq:intruder-score}
\end{equation}
Accordingly, for a threshold $\theta$ (typically $0.5$), the detected intruders in the matrix can be obtained by 
\begin{equation}
\mathcal{I}=\left\{i\in\{1,\ldots,k\}:c_{ i}<\theta\right\}.
\label{eq:intruder}
\end{equation}

\citet{shuttleworth2024lora} find intruders among the top singular directions after LoRA fine-tuning, but rarely after full fine-tuning. They also find that LoRA forgetting is concentrated in these directions and that intruders accumulate during sequential fine-tuning. They further propose scaling down the singular values of these intruder dimensions in $\SigM$ for reducing fine-tuning-induced forgetting.
For instance, in a LLaMA2-7B MetaMath experiment, scaling the top intruder component in each matrix by $0.3$ reduces forgetting by $33.3\%$ with merely a $0.1\%$ drop in task test accuracy.

\begin{figure}[t]
\centering
\includegraphics[width=0.84\columnwidth]{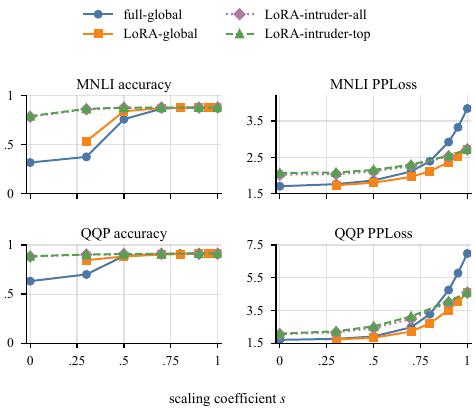}
\caption{Validation accuracy and PPLoss across edit scales on MNLI and QQP ($r=8$).}
\label{fig:scaling-trends}
\end{figure}

\subsection{A Preliminary Empirical Study}
\label{sec:empirical-study}

Reducing an intruder component changes both a selected direction and the total size of the fine-tuning update. We therefore compare intruder scaling with global scaling, which reduces the entire update by the same factor.

\stitle{Evaluation Setup}
For a tuned model $\WM$, we denote by $\mathcal{L}(\WM)$ its fine-tuning training loss. 
Let $\WMN$ be the edited version of $\WM$ by scaling the entire update $\DeltaM$ or its intruder dimensions.
In particular, we measure the {\em PPLoss recovery} and {\em task cost} (i.e., task-loss increase) by
\begin{equation}
\begin{aligned}
\Phi_P(\WMN)
&=P(\WM)-P(\WMN),\\
\Phi_{\mathcal{L}}(\WMN)
&=\mathcal{L}(\WMN)
-\mathcal{L}(\WM),
\end{aligned}
\label{eq:edit-metrics}
\end{equation}
respectively. A positive $\Phi_P(\WMN)$ connotes that the edited model $\WMN$ can recover the pretraining loss, and a positive $\Phi_{\mathcal{L}}(\WMN)$ means that the fine-tuning task loss, i.e., cross-entropy on the training samples, is increased with $\WMN$.

In this empirical study, following \citet{shuttleworth2024lora}, we consider the fine-tuning of RoBERTa-base over the well-known MNLI and QQP tasks~\citep{williams2018mnli,iyer2017qqp}.

\begin{figure}[t]
\centering
\includegraphics[width=0.84\columnwidth]{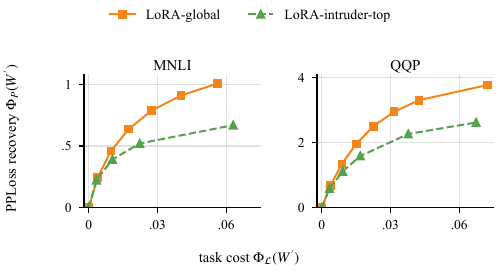}
\caption{Task cost vs. PPLoss recovery for LoRA-global and LoRA-intruder-top on MNLI and QQP ($r=4$).}
\label{fig:global-vs-intruder}
\end{figure}

\stitle{Results and Analyses}
We evaluate four ways of editing the models: the post-hoc scaling of the entire full fine-tuning or LoRA update $\DeltaM$, i.e., $\WMN=\WMO+s\DeltaM$, termed {\em full-global} and {\em LoRA-global}, respectively; and the scaling of all the $k$ intruder dimensions (referred to as {\em LoRA-intruder-all}) and only the top intruder dimension (called {\em LoRA-intruder-top}) in $\WM$. 
Particularly, LoRA-intruder-top is equivalent to LoRA-intruder-all when $k=1$ and to original LoRA if no intruders are detected.
The values of $s$ are listed in Appendix~\ref{app:parameters}.

\Cref{fig:scaling-trends} reports validation accuracy and PPLoss for $s\in\{0,0.3,0.5,0.7,0.8,0.9,0.95,1\}$.
First,~\Cref{fig:scaling-trends} reveals that as $s$ decreases from $1$ to roughly $0.7$, these scaling methods consistently lower PPLoss for both LoRA and full fine-tuning, while validation accuracies remain nearly saturated.
In particular, LoRA-global is able to attain conspicuously lower PPLoss compared to LoRA-intruder-all and LoRA-intruder-top. Similar observation can be made for full-global, which yields a higher PPLoss when $s>0.8$ (consistent with the ``LoRA forgets less'' observation by \citet{biderman2024lora}), but a much lower PPLoss as LoRA-global does for smaller $s$.
In~\Cref{fig:global-vs-intruder}, we additionally plot the PPLoss recovery $\Phi_P(\WMN)$ ($y$-axis) and task cost $\Phi_{\mathcal{L}}(\WMN)$ ($x$-axis) of LoRA-global and LoRA-intruder-top with various $s$ on the MNLI and QQP tasks, which again demonstrates the superiority of LoRA-global.
In Appendix~\ref{app:intruder-norm-control}, we additionally compare
them under matched $\|\WMN-\WM\|_\text{F}$, thereby separating the
effect of direction selection from that of edit magnitude.

Taken together, the above results support that intruders can identify LoRA-specific changes that contribute to forgetting.
However, these ``intruder dimensions'' are neither necessary nor consistently superior for recovering pretraining behavior. Under a matched validation accuracy, global scaling for both full fine-tuning and LoRA recovers more PPLoss, and full fine-tuning even has few or no intruder dimensions as per \citet{shuttleworth2024lora}.
This suggests a more general mechanism shared by both ways and motivates asking why global and intruder scaling can recover pretraining behavior at low task cost.

%% file: tex/method.tex
\section{Methodology}
\label{sec:methodology}

To answer the above question, this section develops a general loss-geometric explanation of post-hoc recovery in \S\ref{sec:analysis} and derives from it a method for selecting update directions using only the pretrained and tuned model weights in \S\ref{sec:method}.

\subsection{Why Does Post-Hoc Scaling Help?}
\label{sec:analysis}

Generally, for any edited model $\WMN$, we define its {\em retraction} from $\WM$ as $\RM:=\WM-\WMN$.
In particular, for the tuned model $\WM=\WMO+\DeltaM$, global scaling produces the edited model $\WMN=\WMO+s\DeltaM$ for $s\in[0,1]$, whose retraction is thus $\RM=(1-s)\DeltaM$.
Note that fine-tuning directly optimizes the task loss $\mathcal{L}$ but not the pretraining loss $P$. At $\WM$, the task loss can therefore be nearly stationary along the learned update, whereas $P$ can still decrease when moving back toward $\WMO$. With positive task curvature, a small retraction can recover pretraining behavior mainly through a first-order change while incurring task cost mainly through curvature. We formalize this local picture below.

We expand the two losses around $\WM$ and differentiate only the target matrices in $\mathcal{M}$. For collections of target matrices, we use the blockwise Frobenius inner product
$\langle\XM,\YM\rangle=\sum_{\ell\in\mathcal{M}}\operatorname{tr}(\XM_\ell^{\top}\YM_\ell)$.
We assume that $P(\cdot)$ and $\mathcal{L}(\cdot)$ are twice continuously differentiable near $\WM$. 
Applying second-order Taylor expansions of $P$ and $\mathcal{L}$ at $\WM$ to the edited model $\WMN=\WM-\RM$ leads to
\begin{align}
\Phi_P(\WM-\RM)
&=\langle\nabla P(\WM),\RM\rangle \notag\\
&\quad-\tfrac12\langle\RM,H_P(\WM)[\RM]\rangle
+o(\|\RM\|_F^2),
\label{eq:P-expansion}\\
\Phi_{\mathcal{L}}(\WM-\RM)
&=-\langle\nabla \mathcal{L}(\WM),\RM\rangle \notag\\
&\quad+\tfrac12\langle\RM,H_{\mathcal{L}}(\WM)[\RM]\rangle
+o(\|\RM\|_F^2),
\label{eq:T-expansion}
\end{align}
where $H_P(\WM)$ and $H_{\mathcal{L}}(\WM)$ represent the Hessians of the two losses at $\WM$.
These expansions identify the terms that govern a small retraction: pretraining recovery $\Phi_P(\WM-\RM)$ is controlled at first order by $\langle\nabla P(\WM),\RM\rangle$, while task cost $\Phi_{\mathcal{L}}(\WM-\RM)$ depends on the task-gradient projection and local task curvature.
The detailed derivation is given in Appendix~\ref{app:taylor-expansions}.

This explanation relies on two conditions:
\begin{enumerate}[leftmargin=1.4em]
\item Along the update $\DeltaM$, moving toward $\WMO$ lowers $P$, while the first-order change in $\mathcal{L}$ is small:
$\langle\nabla P(\WM),\DeltaM\rangle>0$ and
$\langle\nabla \mathcal{L}(\WM),\DeltaM\rangle\approx0$.
\item The task curvature $\langle\DeltaM,H_{\mathcal{L}}(\WM)[\DeltaM]\rangle$ is positive.
\end{enumerate}

For global scaling, let $t=1-s$, so $\RM=t\DeltaM$. Substituting this retraction into \cref{eq:P-expansion,eq:T-expansion}, the first-order pretraining recovery is $t\langle\nabla P(\WM),\DeltaM\rangle$. By Condition 1, the corresponding first-order task term $-t\langle\nabla\mathcal{L}(\WM),\DeltaM\rangle$ is approximately zero. By Condition 2, the task cost therefore contains a small linear component and a substantial positive quadratic component $\tfrac12t^2\langle\DeltaM,H_{\mathcal{L}}(\WM)[\DeltaM]\rangle$.
These terms explain why a small step toward $\WMO$ can recover pretraining behavior with little task cost.

\begin{figure}[t]
\centering
\includegraphics[width=0.66\columnwidth]{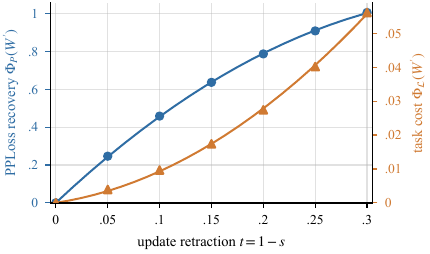}
\caption{PPLoss recovery and task cost with global scaling vs. $t=1-s$ on MNLI with LoRA ($r=4$).}
\label{fig:local-loss-geometry}
\end{figure}

\Cref{fig:local-loss-geometry} illustrates this behavior on MNLI with LoRA ($r=4$). First, pretraining recovery grows approximately linearly with the retraction size, whereas the task-cost curve has a near-zero linear component at the plotted scale and bends upward with positive curvature. 
Both curves are least-squares fits of $at+bt^2$ over $0\le t\le0.3$. More generally, \cref{eq:P-expansion} predicts $\Phi_P(\WM-\RM)\approx\langle\nabla P(\WM),\RM\rangle$ for any small post-hoc edit. \Cref{sec:rq1} tests the two conditions and this prediction across the evaluated edit families.

The same expansion also shows why the choice of direction matters. Global scaling sets $\RM=t\DeltaM$ and applies the same scale to every component of the update. In general, however, different components can provide different amounts of pretraining recovery and incur different task costs. Allowing their scales to vary can therefore obtain more recovery under the same task-loss budget, which motivates our direction-wise method in \S\ref{sec:method}.

\subsection{Direction-wise Post-Hoc Scaling}
\label{sec:method}

We now use the SVD of each update matrix to define orthogonal update directions and derive a selection score computed from only the pretrained and tuned weights.

\stitle{Over-Amplified Directions}
For each target weight matrix $\ell\in\mathcal{M}$, let $\DeltaM_\ell$ denote its update and $q_\ell=\operatorname{rank}(\DeltaM_\ell)$. We express the update via the SVD as
\begin{equation}
\begin{aligned}
\DeltaM_\ell
&=\sum_{i=1}^{q_\ell}\DM_{\ell i},\quad \DM_{\ell i}=\tau_{\ell i}\uvec_{\ell i}\vvec_{\ell i}^{\top},
\end{aligned}
\label{eq:update-svd}
\end{equation}
where $\tau_{\ell i}$, $\uvec_{\ell i}$, and $\vvec_{\ell i}$ are the corresponding singular values, left and right singular vectors. For a rank-$r$ LoRA update, $q_\ell\le r$. Each rank-one component is an \emph{update direction}, and directions within each matrix are orthogonal. We pool all directions and reindex them as $\{\DM_i\}_{i=1}^{Q}$, where $Q=\sum_{\ell\in\mathcal{M}}q_\ell$, and define the direction energy $e_i=\|\DM_i\|_{\mathrm{F}}^2=\tau_i^2$.

Considering direction-wise retractions $\RM=\sum_{i=1}^{Q} t_i \DM_i$ with $0\le t_i\le 1$ and a task-loss budget $\epsilon>0$, we seek direction-wise scales that maximize the {\em first-order pretraining recovery} (FOPR):
\begin{equation}
\begin{aligned}
\max_{0\le t_i\le 1}\quad
&\sum_{i=1}^{Q} t_i \langle\nabla P(\WM),\DM_i\rangle \\
\text{s.t.}\quad &\Phi_{\mathcal{L}}\!\Bigl(\WM-\sum_{i=1}^{Q} t_i \DM_i\Bigr)\le\epsilon.
\end{aligned}
\label{eq:program}
\end{equation}
Global scaling restricts \cref{eq:program} to uniform scales $t_1=\dots=t_Q=t$.

For a small retraction $t\DM_i$ at the $i$-th direction, the FOPR in \cref{eq:P-expansion} is $t g_i$, where $g_i=\langle\nabla P(\WM),\DM_i\rangle$ is called the {\em FOPR coefficient} of $\DM_i$. Next, we define the corresponding task cost as
\begin{equation}
p_i(t)=\max\{\mathcal{L}(\WM-t\DM_i)
-\mathcal{L}(\WM), 0\}.
\label{eq:task-probe}
\end{equation}
When $\RM=t\DM_i$, the objective in \cref{eq:program} is $t g_i$, and its constraint becomes $p_i(t)\le\epsilon$.
Based thereon, below we formally define the {\em Over-Amplified Direction} (OAD).

\begin{definition}[Over-Amplified Direction (OAD)]
\label{def:overamplified}
Given $t\in(0,1]$, FOPR threshold $\gamma_g>0$, and task cost threshold $\gamma_p\ge0$, the set of over-amplified directions of a tuned model is $\{i\in [Q]:g_i\ge\gamma_g,\ p_i(t)\le\gamma_p\}$.
\end{definition}
Intuitively, these directions contribute strongly to pretraining forgetting but little to the tuned task, suggesting that fine-tuning has amplified them beyond what the task requires.
For example, on MNLI with LoRA ($r=4$), we use $t=0.3$, estimate $p_i(t)$ on $2000$ training examples, and set $\gamma_g$ and $\gamma_p$ to the 0.75 quantile of $\{g_i\}$ and the median of $\{p_i(t)\}$, respectively. 
Shrinking the resulting OADs recovers $0.509$ pretraining loss with merely a $0.0062$ increase in training loss, while increasing the same directions produces forgetting (see details in Appendix Table~\ref{tab:dissociation}).

Picking ideal OADs by Definition~\ref{def:overamplified} requires both $g_i$ and $p_i(t)$, which is impractical. 
Empirically, scaling directions with high FOPR coefficient $g_i$ often leads to low task cost $p_i(t)$ (Appendix~\ref{app:direction-intervention}).
However, {\em approximately} identifying OADs via $g_i$-based ranking still requires pretraining gradients, which are unavailable without access to pretraining data, and thus motivates us to find a cheap and effective proxy for it.

\begin{figure}[t]
\centering
\includegraphics[width=0.76\columnwidth]{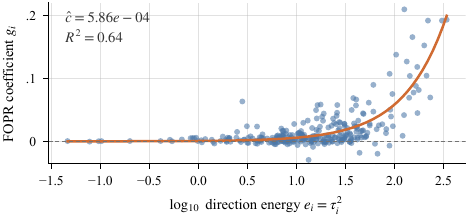}
\caption{Correlation between the FOPR coefficient $g_i$ and direction energy $e_i$ on MNLI with LoRA ($r=4$).}
\label{fig:g-energy}
\end{figure}

\stitle{Energy as Proxy for Identifying OADs}
For each nonzero direction $\DM_i$, let $\widehat{\DM}_i=\DM_i/\tau_i$ and let
$\bar H_P=\int_0^1 H_P(\WMO+u\DeltaM)\,\mathrm{d}u$ be the pretraining Hessian averaged along the segment from $\WMO$ to $\WM$. Integrating the change in the pretraining gradient along this path gives
\begin{equation}
\begin{aligned}
g_i = & \langle\nabla P(\WMO),\DM_i\rangle +e_i
\langle\widehat{\DM}_i,\bar H_P[\widehat{\DM}_i]\rangle\\
& +\sum_{j\ne i}
\langle\DM_i,\bar H_P[\DM_j]\rangle.
\end{aligned}
\label{eq:g-decomposition}
\end{equation}
The second term is proportional to the direction energy $e_i$, with the pretraining curvature along that direction, averaged over this segment, as its coefficient. This motivates testing whether $e_i$ tracks $g_i$. We refer interested readers to Appendix~\ref{app:derivations} for detailed derivation.
On MNLI with LoRA ($r=4$), $e_i$ and $g_i$ are positively correlated as displayed in Figure~\ref{fig:g-energy}, yielding a Pearson correlation of $0.80$. This positive association holds across all $16$ RoBERTa settings, where the top-third overlap between $e_i$ and $g_i$ stays above the $33.3\%$ chance level (Appendix Table~\ref{tab:energy-g-generality}).

Consider retracting a subset of directions $S\subseteq[Q]$ along $\DM_S=\sum_{i\in S}\DM_i$. Let $G_S=\sum_{i\in S}g_i$ be its first-order recovery slope and $\kappa_{\mathcal{L},S}=\langle\DM_S,H_{\mathcal{L}}(\WM)[\DM_S]\rangle$ its task curvature. When the first-order task slope vanishes along $\DM_S$, inverting the local expansion of $\Phi_P(\WM-t\DM_S)$ shows that the task cost at matched recovery $\rho$ scales as $\tfrac12(\kappa_{\mathcal{L},S}/G_S^2)\rho^2$ (Appendix~\ref{app:cost-vs-recovery}). This zero-slope condition holds at full-model stationarity, and for LoRA it also holds at factor stationarity for any SVD subset $S$. Subsets that capture more first-order recovery $G_S$ relative to their task curvature $\kappa_{\mathcal{L},S}$ therefore incur lower task cost at matched recovery. Since $e_i$ tracks $g_i$, ranking directions by $e_i$ gives a weight-only rule for selecting candidate OADs.

Specifically, for $k\in[Q]$, let $\operatorname{TopK}_k(\{e_i\}_{i=1}^Q)$ return the indices of the $k$ largest direction-energy scores.
The edited model becomes
\begin{equation}
\WMN
=\WM-(1-s)
\sum_{i\in\operatorname{TopK}_k(\{e_i\}_{i=1}^Q)}\DM_i,
\label{eq:topk-edit}
\end{equation}
which essentially scales the $k$ identified approximate OADs in $\DeltaM$ by a factor of $s$ and leaves the remaining directions untouched.
We refer to this procedure as energy-based OAD selection.

%% file: tex/experiments.tex
\section{Experiments}
\label{sec:experiments}

We evaluate LoRA and full fine-tuning across four encoder tasks and two decoder model families. We ask whether the conditions and first-order prediction hold (RQ1), whether OAD selection improves recovery at matched task cost (RQ2), and whether it transfers to decoder models (RQ3). Table~\ref{tab:settings} summarizes the models, tasks, and fine-tuning settings; Appendix~\ref{app:protocol} gives protocol details and Appendix~\ref{app:additional-results} additional analyses.

\begin{table}[t]
\centering
\small
\setlength{\tabcolsep}{1.0pt}
\begin{tabular*}{0.98\columnwidth}{@{\extracolsep{\fill}}ccc@{}}
\toprule
{\bf Model} & {\bf Tasks} & {\bf Fine-tuning} \\
\midrule
\makecell{RoBERTa-\\base} & \makecell{MNLI, QQP,\\ SST-2, SNLI} & LoRA ($r=4,8,16$); full \\
LLaMA-2-7B & \makecell{MetaMath, Magicoder,\\ Commonsense170K} & LoRA ($r=16$); full \\
LLaMA-3-8B & MetaMath, Magicoder & LoRA ($r=16,64$); full \\
\bottomrule
\end{tabular*}
\caption{Models, tasks, and fine-tuning settings.}
\label{tab:settings}
\end{table}

\subsection{RQ1: Conditions and First-Order Prediction}
\label{sec:rq1}

Across the eight MNLI and QQP checkpoints, the pretraining slope and fitted task curvature have the signs required by Conditions 1 and 2, with $R^2\ge0.998$ for the quadratic fits. Appendix Table~\ref{tab:snli-sst2-geometry} shows the same pattern on SST-2 and SNLI. On MNLI with LoRA ($r=4$), the task-gradient projection is only $1.2\%$ of the pretraining slope, and for $t\le0.01$ the slope of $\Phi_P(\WM-t\DeltaM)$ agrees with the first-order prediction to within $1\%$.

\begin{figure}[t!]
\centering
\includegraphics[width=0.84\columnwidth]{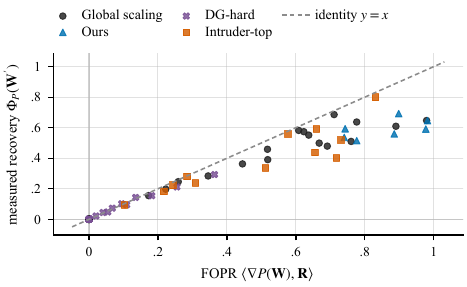}
\caption{PPLoss recovery $\Phi_P(\WMN)$ vs. FOPR $\langle\nabla P(\WM),\RM\rangle$ over $[0,1]$. FAPM points have FOPR $>1$ and appear in Appendix Figure~\ref{fig:screening-full}.}
\label{fig:screening-off}
\end{figure}

Figure~\ref{fig:screening-off} compares measured recovery with the FOPR prediction $\langle\nabla P(\WM),\RM\rangle$ across five edit families. For the $37$ points with $|\langle\nabla P(\WM),\RM\rangle|\le0.1$, the zero-intercept regression slope is $1.05$, showing that the prediction is well calibrated locally. Across all $147$ points, the pooled Pearson correlation remains $0.955$, indicating that FOPR preserves the relative recovery trend across edit families. At larger predicted values, measured recovery falls below the identity line as higher-order effects accumulate (Appendix~\ref{app:screening}). Thus, FOPR reliably ranks local edits, but does not provide an exact estimate for large retractions.

\subsection{RQ2: Method Comparison at Matched Task Cost}
\label{sec:rq2}

We evaluate our OAD selection and prior post-hoc methods on the $16$ RoBERTa settings in Table~\ref{tab:settings}, using the pretraining recovery $\Phi_P$ and task cost $\Phi_{\mathcal{L}}$ defined in \cref{eq:edit-metrics}. Each method is evaluated on a prespecified parameter grid without parameter selection. For a method point at task cost $x$ within the sampled global-scaling range, we interpolate the global-scaling curve and define
\begin{equation}
\mathrm{adv}(x)=\text{recovery}_{\text{method}}(x)-\text{recovery}_{\text{global}}(x).
\label{eq:advantage}
\end{equation}
Table~\ref{tab:main-advantage} reports the mean advantage over the eligible points.

\begin{figure}[t!]
\centering
\includegraphics[width=0.82\columnwidth]{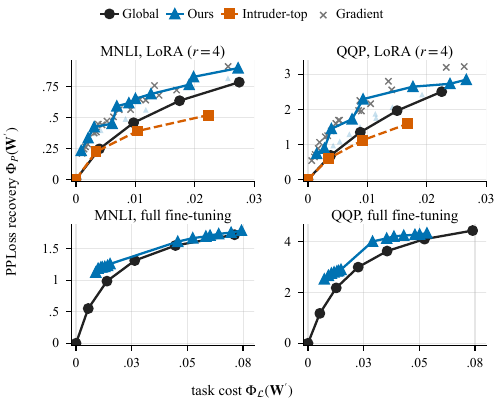}
\caption{$\Phi_P(\WMN)$ vs. $\Phi_{\mathcal{L}}(\WMN)$ on various encoder settings.}
\label{fig:frontier-main}
\end{figure}

We compare with global scaling, intruder-top, DG-hard \citep{abro2026spectral}, FAPM \citep{huang2025fapm}, TIES \citep{yadav2023ties}, and LiNeS \citep{wang2025lines}. Figure~\ref{fig:frontier-main} shows representative recovery--cost frontiers, including the gradient reference defined in Appendix~\ref{app:parameters}; Tables~\ref{tab:main-advantage} and~\ref{tab:matched-acc} report all $16$ settings.

\begin{table}[t!]
\centering
\footnotesize
\setlength{\tabcolsep}{0.85pt}
\begin{tabular*}{\columnwidth}{@{\extracolsep{\fill}}llrrrrrr@{}}
\toprule
Task & Setting & intr. & DG & FAPM & TIES & LiNeS & Ours \\
\midrule
MNLI & LoRA ($r=4$)  & $-0.21$ & ---     & $-0.07$ & $-0.11$ & $-0.23$ & $\mathbf{+0.12}$ \\
MNLI & LoRA ($r=8$)  & $+0.03$ & ---     & $+0.01$ & $-0.08$ & $-0.18$ & $\mathbf{+0.10}$ \\
MNLI & LoRA ($r=16$) & $+0.02$ & ---     & $-0.00$ & $-0.07$ & $-0.12$ & $\mathbf{+0.04}$ \\
MNLI & full           & ---     & $-1.06$ & $+0.01$ & $+0.04$ & $-0.53$ & $\mathbf{+0.11}$ \\
QQP  & LoRA ($r=4$)  & $-0.55$ & ---     & $-0.20$ & $-0.06$ & $-0.56$ & $\mathbf{+0.27}$ \\
QQP  & LoRA ($r=8$)  & $\mathbf{+0.25}$ & --- & $-0.09$ & $-0.07$ & $-0.40$ & $+0.17$ \\
QQP  & LoRA ($r=16$) & $-0.25$ & ---     & $-0.04$ & $-0.05$ & $-0.30$ & $\mathbf{+0.08}$ \\
QQP  & full           & ---     & $-2.14$ & $+0.02$ & $+0.02$ & $-1.15$ & $\mathbf{+0.41}$ \\
SST-2 & LoRA ($r=4$) & $-0.01$ & ---     & $+0.00$ & $-0.01$ & $-0.04$ & $\mathbf{+0.01}$ \\
SST-2 & LoRA ($r=8$) & $-0.05$ & ---     & $-0.01$ & $-0.06$ & $-0.09$ & $\mathbf{+0.04}$ \\
SST-2 & LoRA ($r=16$) & $\mathbf{+0.11}$ & --- & $+0.00$ & $-0.10$ & $-0.29$ & $+0.08$ \\
SST-2 & full          & ---     & $-0.38$ & $+0.03$ & $+0.03$ & $-0.16$ & $\mathbf{+0.05}$ \\
SNLI & LoRA ($r=4$)  & $-0.53$ & ---     & $-0.13$ & $-0.12$ & $-0.32$ & $\mathbf{+0.10}$ \\
SNLI & LoRA ($r=8$)  & $-0.41$ & ---     & $-0.20$ & $-0.44$ & $-0.58$ & $\mathbf{+0.23}$ \\
SNLI & LoRA ($r=16$) & $-0.29$ & ---     & $-0.53$ & $-1.26$ & $-1.67$ & $\mathbf{+0.23}$ \\
SNLI & full           & ---     & $-0.63$ & $+0.02$ & $+0.05$ & $-0.42$ & $\mathbf{+0.09}$ \\
\bottomrule
\end{tabular*}
\caption{Mean matched-cost advantage over global scaling across $16$ settings (intr.\ = intruder-top, DG = DG-hard; ``---'' denotes inapplicable methods).}
\label{tab:main-advantage}
\end{table}

\begin{table}[t!]
\centering
\footnotesize
\setlength{\tabcolsep}{0.7pt}
\begin{tabular*}{\columnwidth}{@{\extracolsep{\fill}}llrrrrrrr@{}}
\toprule
Task & Setting & $F_{\mathrm{pre}}$ & glob. & intr. & DG & FAPM & LiNeS & Ours \\
\midrule
MNLI & LoRA ($r=4$)  & 1.32 & 1.01 & 0.52 & ---  & 0.84 & 0.67 & \textbf{1.07} \\
MNLI & LoRA ($r=8$)  & 1.02 & 0.77 & 0.58 & ---  & 0.56 & 0.43 & \textbf{0.79} \\
MNLI & LoRA ($r=16$) & 0.85 & 0.39 & 0.23 & ---  & 0.52 & 0.27 & \textbf{0.54} \\
MNLI & full           & 2.24 & 1.55 & ---  & 0.14 & 1.62 & 0.93 & \textbf{1.67} \\
QQP  & LoRA ($r=4$)  & 4.20 & 2.95 & 1.57 & ---  & 1.45 & 1.99 & \textbf{3.08} \\
QQP  & LoRA ($r=8$)  & 2.99 & 1.96 & 2.15 & ---  & 1.76 & 1.18 & \textbf{2.30} \\
QQP  & LoRA ($r=16$) & 2.77 & 1.84 & 1.22 & ---  & 1.65 & 1.46 & \textbf{2.16} \\
QQP  & full           & 5.22 & 4.10 & ---  & 0.21 & 3.91 & 2.37 & \textbf{4.85} \\
SST-2 & LoRA ($r=4$) & 0.29 & 0.15 & 0.13 & ---  & 0.19 & 0.06 & \textbf{0.20} \\
SST-2 & LoRA ($r=8$) & 0.50 & 0.26 & 0.22 & ---  & 0.17 & 0.23 & \textbf{0.28} \\
SST-2 & LoRA ($r=16$) & 1.12 & 0.43 & 0.22 & --- & 0.39 & 0.38 & \textbf{0.81} \\
SST-2 & full          & 1.03 & 0.84 & ---  & 0.02 & \textbf{0.89} & 0.66 & \textbf{0.89} \\
SNLI & LoRA ($r=4$)  & 1.35 & \textbf{0.94} & 0.31 & --- & 0.51 & 0.58 & 0.79 \\
SNLI & LoRA ($r=8$)  & 2.36 & 1.71 & 0.67 & ---  & 1.18 & 1.03 & \textbf{1.76} \\
SNLI & LoRA ($r=16$) & 6.98 & \textbf{2.59} & 0.58 & --- & 1.07 & 0.68 & 2.19 \\
SNLI & full           & 1.59 & \textbf{1.20} & --- & 0.19 & 1.06 & 0.70 & 1.14 \\
\bottomrule
\end{tabular*}
\caption{Best PPLoss recovery with a validation-accuracy drop of at most $0.5\%$, alongside initial forgetting $F_{\mathrm{pre}}$ (glob.\ = global scaling, intr.\ = intruder-top, DG = DG-hard; ``---'' denotes inapplicable methods; tuned accuracies and recovery shares are in Appendix Table~\ref{tab:table3-normalized}).}
\label{tab:matched-acc}
\end{table}

Our OAD selection achieves positive mean matched-cost advantage over global scaling in all $16$ settings, and gives the largest advantage among all baselines in $14$ of them. Under the $0.5\%$ accuracy limit, it matches or exceeds every baseline in $13$ of $16$ settings, recovering $31\%$--$93\%$ of initial forgetting, while the prior baselines vary across settings. The three exceptions are on SNLI in Table~\ref{tab:matched-acc}, where global scaling leads even though our method remains ahead at matched task cost. There, global scaling retains slightly higher validation accuracy at the same task cost, leaving more edits within the $0.5\%$ accuracy limit (Appendix Table~\ref{tab:table3-normalized}).

We report direction-selection ablations and small-step matched-recovery probes in Appendix~\ref{app:selection-ablations}, and multi-seed runs in Appendix~\ref{app:multiseed}. On the same edit grid, selecting directions by energy $e_i$ or by FOPR $g_i$ beats global scaling in all $16$ settings, whereas random and lowest-energy subsets perform worse on average. Multi-seed encoder runs show the same trend, with positive matched-cost gains over global scaling in every run (Appendix Table~\ref{tab:multiseed}).

\subsection{RQ3: Transfer to Decoder Language Models}
\label{sec:rq3}

We compare our OAD selection with WiSE-FT \citep{wortsman2022wiseft}, FAPM \citep{huang2025fapm}, DG-hard \citep{abro2026spectral}, intruder-top \citep{shuttleworth2024lora}, and norm-matched global scaling (Global) on four MetaMath checkpoints from two LLaMA families. GSM8K accuracy measures mathematical-reasoning performance after MetaMath fine-tuning, whereas retention is the mean accuracy on MMLU, HellaSwag, ARC-Challenge, and WinoGrande. All methods use fixed settings detailed in Appendix~\ref{app:parameters}. Table~\ref{tab:benchmark-summary} reports the results, with the best and second-best post-hoc values in GSM8K and Ret.\ bolded and underlined. Additional decoder results are reported in Appendix Tables~\ref{tab:decoder-inventory} and~\ref{tab:decoder-extended} and Figure~\ref{fig:llm-frontier}.

\begin{table}[t!]
\centering
\footnotesize
\setlength{\tabcolsep}{0.8pt}
\begin{tabular*}{\columnwidth}{@{\extracolsep{\fill}}ccc|c|ccccc@{}}
\toprule
Model & FT & Method & GSM8K & MMLU & Hella. & ARC-C & Wino. & Ret. \\
\midrule
\multirow{13}{*}{\rotatebox{90}{LLaMA-2-7B}} & \multirow{7}{*}{\rotatebox{90}{\makecell{LoRA \\ ($r=16$)}}} & base & 13.7 & 41.0 & 76.2 & 44.9 & 69.4 & 57.9 \\
 &  & tuned & 53.8 & 40.7 & 74.7 & 45.1 & 68.7 & 57.3 \\
 &  & WiSE-FT & 36.9 & 43.3 & 76.3 & 47.1 & 69.3 & \textbf{59.0} \\
 &  & FAPM & 51.6 & 41.4 & 75.4 & 45.8 & 69.9 & 58.1 \\
 &  & intr.-top & \underline{52.3} & 41.4 & 75.2 & 45.7 & 69.0 & 57.8 \\
 &  & Global & 52.1 & 41.8 & 75.2 & 46.1 & 69.7 & \underline{58.2} \\
 &  & Ours & \textbf{52.4} & 41.6 & 75.2 & 46.0 & 69.0 & 58.0 \\ \cline{3-9}
 & \multirow{6}{*}{\rotatebox{90}{\makecell{Full}}} & tuned & 65.5 & 38.5 & 73.3 & 42.0 & 69.3 & 55.8 \\
 &  & WiSE-FT & 51.0 & 41.8 & 76.0 & 45.5 & 70.6 & \textbf{58.5} \\
 &  & FAPM & 32.6 & 40.9 & 74.0 & 44.6 & 71.0 & \underline{57.6} \\
 &  & DG-hard & 63.1 & 39.1 & 73.9 & 43.6 & 69.2 & 56.4 \\
 &  & Global & \underline{63.5} & 40.3 & 74.1 & 43.8 & 69.4 & 56.9 \\
 &  & Ours & \textbf{65.1} & 40.5 & 74.0 & 43.5 & 69.5 & 56.9 \\
\midrule
\multirow{13}{*}{\rotatebox{90}{LLaMA-3-8B}} & \multirow{7}{*}{\rotatebox{90}{\makecell{LoRA \\ ($r=16$)}}} & base & 49.1 & 62.1 & 79.2 & 53.6 & 73.0 & 67.0 \\
 & & tuned & 73.2 & 60.8 & 78.8 & 51.2 & 71.7 & 65.6 \\
 &  & WiSE-FT & 70.2 & 63.6 & 79.9 & 54.6 & 73.4 & \textbf{67.9} \\
 &  & FAPM & 72.7 & 61.5 & 79.1 & 52.0 & 72.8 & 66.4 \\
 &  & intr.-top & 73.1 & 60.8 & 78.8 & 51.2 & 72.4 & 65.8 \\
 &  & Global & \textbf{74.5} & 61.8 & 79.3 & 52.7 & 72.3 & \underline{66.5} \\
 &  & Ours & \underline{74.1} & 61.7 & 79.1 & 52.7 & 72.3 & \underline{66.5} \\ \cline{3-9}
 & \multirow{6}{*}{\rotatebox{90}{\makecell{Full}}} & tuned & 78.5 & 56.5 & 75.2 & 49.3 & 72.5 & 63.4 \\
 &  & WiSE-FT & 72.9 & 61.4 & 78.2 & 55.4 & 73.4 & \underline{67.1} \\
 &  & FAPM & 65.0 & 62.6 & 77.9 & 54.9 & 74.0 & \textbf{67.4} \\
 &  & DG-hard & \underline{77.6} & 56.9 & 75.4 & 50.0 & 72.8 & 63.8 \\
 &  & Global & 76.9 & 57.8 & 75.9 & 50.7 & 73.6 & 64.5 \\
 &  & Ours & \textbf{78.9} & 58.5 & 76.1 & 50.8 & 72.7 & 64.5 \\
\bottomrule
\end{tabular*}
\caption{Benchmark accuracies (\%) for MetaMath checkpoints. Global denotes norm-matched global scaling; Ret.\ denotes the mean accuracy on MMLU, HellaSwag, ARC-Challenge, and WinoGrande.}
\label{tab:benchmark-summary}
\end{table}

Across the four MetaMath settings, our method improves retention over the tuned checkpoint by $0.7$--$1.1$ points. It improves both GSM8K and retention on LLaMA-3, while keeping the GSM8K drop on LLaMA-2 within $1.4$ points. Against norm-matched global scaling, it gains $1.6$--$2.0$ points on GSM8K after full fine-tuning at the same retention and performs similarly under LoRA. It also outperforms intruder-top and DG-hard on both metrics wherever they apply. WiSE-FT and FAPM sometimes obtain higher retention, but with GSM8K drops of up to $16.9$ and $32.9$ points, respectively. Retention gains alone can come from undoing fine-tuning. At the fixed settings in Table~\ref{tab:benchmark-summary}, our method instead improves retention while preserving downstream accuracy. The same balance holds across five additional LLaMA checkpoints covering code generation, commonsense tuning, and higher-rank LoRA (Appendix Table~\ref{tab:decoder-extended}). In every setting, it improves retention, TriviaQA \citep{joshi2017triviaqa}, and GSM8K over the tuned model, with code pass@1 on Magicoder either rising or dropping by at most $1.2$ points.

%% file: tex/discussion.tex
\section{Discussion}
\label{sec:discussion}

Our findings extend the explanation based on intruder dimensions by identifying a more general mechanism shared by LoRA and full fine-tuning.
Shrinking intruder dimensions can alleviate LoRA-induced forgetting, but full fine-tuning also exhibits forgetting, and retracting its update reduces pretraining loss despite the presence of few or no detected intruders.
Across the $12$ encoder LoRA settings, intruder counts correlate strongly with total update norm (Spearman $r_s=0.97$), but show little relation to forgetting once update norm is controlled (Appendix~\ref{app:checkpoint-statistics}).
Combined with the norm-matched controls in Appendix Table~\ref{tab:intruder-norm-control}, these results suggest that intruders mainly reflect large LoRA updates. On their own, they do not explain forgetting.
Our local analysis explains this broader effect: when the downstream-task gradient along a retraction direction is small, retraction can reduce pretraining loss at first order while increasing task loss mainly through curvature. This motivates OADs as a more general characterization, with direction energy serving as an approximate signal for identifying them.

Our analysis is local, and forgetting is measured by pretraining loss on fixed evaluation data. Direction energy is only an approximate ranking signal. Larger interventions and sequential fine-tuning remain to be studied.

%% file: tex/appendix.tex
\appendix

\section{Experimental Setup}
\label{app:protocol}

\subsection{Models and Fine-Tuning}
\stitle{Fine-tuning tasks}
The encoder tasks are MNLI and SNLI for natural language inference, QQP for duplicate-question detection, and SST-2 for sentiment classification \citep{williams2018mnli,bowman2015snli,iyer2017qqp,socher2013sst2}. The decoder fine-tuning datasets are MetaMathQA for mathematical reasoning, Magicoder for code generation, and Commonsense170K for commonsense instruction tuning \citep{yu2024metamath,wei2024magicoder,hu2023llmadapters}. These datasets cover distinct task types and allow the same post-hoc edits to be tested on both encoder and decoder models. The main decoder benchmark uses MetaMathQA; Magicoder and Commonsense170K are included in the additional decoder analyses.

\stitle{Checkpoint sources}
We use LLaMA-2-7B and LLaMA-3-8B as the decoder base models \citep{touvron2023llama2,grattafiori2024llama3}. We train all RoBERTa and LLaMA-3-8B checkpoints in the main experiments. We also train the LLaMA-2 MetaMath LoRA checkpoint using the Math instruction-fine-tuning recipe of \citet{biderman2024lora}; the corresponding LLaMA-2 full checkpoint is released by the same work. Table~\ref{tab:training-configs} summarizes these runs.

\begin{table*}[t]
\centering
\small
\setlength{\tabcolsep}{2.2pt}
\begin{tabular*}{\textwidth}{@{\extracolsep{\fill}}lllclrrrr@{}}
\toprule
Model & Task & Fine-tuning & Source & Optimizer & Learning rate & Epochs & Global batch & Checkpoint \\
\midrule
\multirow{4}{*}{RoBERTa-base}
 & \multirow{4}{*}{\makecell{MNLI, QQP,\\ SST-2, SNLI}}
 & LoRA ($r=4$)  & Ours & Adam & $3{\times}10^{-4}$   & $\le5$ & 16 & best val. \\
 & & LoRA ($r=8$)  & Ours & Adam & $1.5{\times}10^{-4}$ & $\le5$ & 16 & best val. \\
 & & LoRA ($r=16$) & Ours & Adam & $7.5{\times}10^{-5}$ & $\le5$ & 16 & best val. \\
 & & full            & Ours & Adam & $1{\times}10^{-5}$   & $\le5$ & 16 & best val. \\
\midrule
\multirow{2}{*}{LLaMA-2-7B}
 & \multirow{2}{*}{MetaMathQA}
 & LoRA ($r=16$) & Ours & LionW & $1{\times}10^{-4}$ & 2 & 768 & final \\
 & & full & Released & LionW & $1{\times}10^{-5}$ & --- & 768 & released \\
\midrule
\multirow{2}{*}{LLaMA-3-8B}
 & \multirow{2}{*}{MetaMathQA}
 & LoRA ($r=16$) & Ours & LionW & $1{\times}10^{-4}$ & 7 & 768 & final \\
 & & full & Ours & LionW & $3{\times}10^{-6}$ & 2 & 768 & best val. \\
\bottomrule
\end{tabular*}
\caption{Training configurations for the primary fine-tuned checkpoints.}
\label{tab:training-configs}
\end{table*}

\stitle{Shared settings}
The RoBERTa runs use a linear schedule with $6\%$ warmup, no weight decay, and maximum sequence length $512$.
Following the controlled RoBERTa setup of \citet{shuttleworth2024lora}, both LoRA (with $\alpha=2r$) and full fine-tuning operate on the same 72 linear weight matrices. 
Decoder LoRA uses all-linear adapters with $\alpha=2r$. Locally trained decoder runs use bf16, maximum sequence length $1024$, response-only loss, cosine decay to $1\%$ of the peak learning rate, $10\%$ warmup, no weight decay, and gradient clipping at $1$. LionW uses $\beta=(0.9,0.95)$. LoRA adapters are merged before editing. The RoBERTa runs and the main LLaMA-2-7B and LLaMA-3-8B LoRA runs use one GPU each. LLaMA-3-8B full fine-tuning uses DeepSpeed ZeRO-3 on four GPUs.

Direction-wise edits retain every nonzero LoRA direction and the leading $64$ directions per matrix for encoder full fine-tuning. Dense decoder checkpoints are edited through update directions; decoder LoRA uses $r=16$ unless Table~\ref{tab:decoder-inventory} specifies $r=64$.

The additional LLaMA-2 Magicoder full checkpoint is released by \citet{biderman2024lora}; its Commonsense170K LoRA checkpoint is trained by us. The additional LLaMA-3-8B MetaMath ($r=64$) and Magicoder checkpoints are also trained by us. Table~\ref{tab:decoder-inventory} lists these additional checkpoints.

\subsection{Pretraining-Loss Data}

For RoBERTa, $P$ uses OpenWebText, CC-News, Stories, and BookCorpus with source weights $38/76/31/16$. The evaluation cache contains $128$ texts per source ($512$ in total), and the gradient cache contains $32$ texts per source ($128$ in total). Both use $16$ masked positions per text sampled with a fixed seed. We use the $512$-text cache for all post-hoc edit evaluations and recovery curves (Tables~\ref{tab:main-advantage}--\ref{tab:matched-acc}, \ref{tab:accuracy-budget-sensitivity}, \ref{tab:selection-ablation}--\ref{tab:matched-recovery-probes}, and~\ref{tab:table3-normalized}--\ref{tab:multiseed}). The $128$-text cache is used for pretraining gradients $\nabla P(\WM)$, including the FOPR coefficients $g_i$, the gradient reference, the projections in Table~\ref{tab:snli-sst2-geometry}, and the forgetting values logged alongside gradient statistics in Table~\ref{tab:alignment}.

For decoder models, $P$ is the causal mean token negative log-likelihood on $128$ C4 documents \citep{raffel2020c4}. Evaluation uses maximum sequence length $2048$ and stride $512$.

\subsection{Task Loss and Validation Data}

Encoder task cost is the cross-entropy increase on the first $20$k training examples. Validation loss and accuracy use the full validation splits: $9815$ examples for MNLI-matched and $40{,}430$ for QQP. The direction-level probe in \Cref{eq:task-probe} uses a fixed subset of $2000$ training examples.

Decoder task cost is the mean cross-entropy over response tokens in the training prompt format, using maximum sequence length $1024$. Decoder loss evaluation uses bf16, $128$ task examples, and seed $42$.

\subsection{Gradient and Curvature Computation}

All encoder gradients are computed with respect to the \(72\) target matrices, and the directional loss curves vary only these matrices. The global pretraining-recovery slope \(\langle\nabla P(\WM),\DeltaM\rangle\) and the direction-level coefficients \(g_i\) are computed with eager attention. To characterize the finite-step loss geometry, we separately fit \(\Phi_P(\WM-t\DeltaM)\) and \(\Phi_{\mathcal L}(\WM-t\DeltaM)\) to \(at+bt^2\) over \(0\le t\le0.3\). The quadratic coefficient of the task-cost fit is used as a finite-range measure of upward curvature, rather than as an exact estimate of the Hessian at \(t=0\). The relative difference between the finite-step pretraining-recovery slope \(\Phi_P(\WM-t\DeltaM)/t\) and \(\langle\nabla P(\WM),\DeltaM\rangle\) is \(-0.6\%\) at \(t=0.005\), \(-0.8\%\) at \(t=0.01\), \(-4\%\) at \(t=0.05\), and \(-33\%\) at \(t=0.3\).

\subsection{Benchmark Evaluation}

GSM8K \citep{cobbe2021gsm8k} uses its full $1319$-example test set with greedy decoding and maximum generation length $512$. MMLU \citep{hendrycks2021mmlu} ($14{,}042$ examples), HellaSwag \citep{zellers2019hellaswag} ($10{,}042$), ARC-Challenge \citep{clark2018arc} ($1172$), and WinoGrande \citep{sakaguchi2020winogrande} ($1267$) are evaluated with lm-eval-harness \citep{gao2024evalharness}. Retention is their mean accuracy. GSM8K is reported separately as the fine-tuning task. For the extended decoder evaluations in Table~\ref{tab:decoder-extended}, TriviaQA \citep{joshi2017triviaqa} ($17{,}944$ examples, exact match) is evaluated with lm-eval-harness, and HumanEval \citep{chen2021humaneval} ($164$ problems) and MBPP \citep{austin2021mbpp} ($500$ problems) are evaluated by pass@1 under isolated sandbox execution.

The benchmark comparison uses one fixed setting per update type. For LoRA, our OAD selection scales the top third of nonzero directions ranked by $e_i$ by $s=0.85$; for full fine-tuning, it scales the top $0.6\%$ of full-SVD directions ranked by $e_i$ by $s=0.7$. These settings retract approximately $11\%$--$15\%$ of the update Frobenius norm.

\stitle{Editing cost}
Energy-based OAD selection requires a one-time SVD of each update matrix. For the LLaMA-2-7B and LLaMA-3-8B MetaMath full checkpoints, loading the weights, computing untruncated update SVDs on CPU without GPU workspace, and writing reusable caches took about $19$ and $26$ minutes, respectively, occupying $41$ and $39$ GB. All primary benchmark evaluations use these untruncated caches. When only the top $0.6\%$ of singular directions are needed for a single edit, randomized truncated SVD with $6$ power iterations avoids storing the full cache. On one A100 80GB GPU, this takes $37.2$ s with $0.35$ GB extra GPU memory on LLaMA-2-7B Magicoder full, and $23.0$ s with $0.45$ GB on LLaMA-3-8B Magicoder full. Global scaling requires only weight interpolation and no SVD or direction cache.

Our experiments use Ubuntu 22.04.5 LTS on an AMD EPYC 9754 CPU with eight NVIDIA A100 80GB GPUs. The software environment uses Python 3.13.11, PyTorch 2.10.0 with CUDA 12.8, Transformers 5.2.0, PEFT 0.18.1, and Datasets 4.5.0. Decoder benchmark evaluation additionally uses lm-eval-harness 0.4.11. Tokenizers and generation configurations are loaded from the corresponding base-model repositories. The lm-eval random seed is $0$, and the NumPy, PyTorch, and few-shot seeds are $1234$. LLaMA evaluations use batch size $16$. GSM8K uses greedy decoding with $512$ generated tokens. Each primary result is based on one run, and multi-seed encoder stability runs are reported in Table~\ref{tab:multiseed}. Exact evaluation commands and checkpoint identifiers are provided with the released code.

\subsection{Parameter Settings}
\label{app:parameters}
\stitle{Encoder edit grids}
For the $16$ encoder settings, global scaling uses
$$s\in\{0.95,0.9,0.85,0.8,0.75,0.7,0.6,0.5,0.4,0.3,0.2\}.$$
Our OAD selection picks $s\in\{0.85,0.7,0.5\}$ and
\begin{equation*}
\begin{gathered}
k/Q\in\{0.05,0.083,0.125,0.167,0.25,0.333,0.5\}.
\end{gathered}
\end{equation*}
Intruder-top detects directions with $k=10$ and $\theta=0.5$ using \Cref{eq:intruder}, and uses $s\in\{0.9,0.8,0.7,0.5,0.3\}$ on LoRA checkpoints.
DG-hard applies the Donoho-Gavish threshold to each update matrix. FAPM uses pruning rates $\{0.01,0.03,0.05,0.1,0.25,0.5,0.75,0.9,0.95\}$, TIES uses trim rates $\{0.9,0.7,0.5,0.3,0.2,0.1\}$, and LiNeS scales layer $d\in\{0,\dots,L-1\}$ linearly by $s_d=\gamma+(1-\gamma)d/(L-1)$ across nine schedules $\gamma\in\{0.0,0.2,0.3,0.4,0.5,0.6,0.7,0.8,0.9\}$ \citep{wang2025lines}. The gradient reference ranks directions by $[g_i]_+/(p_i(0.3)+\eta)$ and uses the same $(k,s)$ grid as our OAD selection for LoRA ($r=4$). Its stabilizer $\eta$ is the larger of $10^{-7}$ and the fifth percentile of the nonzero absolute direction-level task-loss changes.

Matched-cost advantage is computed against linear interpolation of the global-scaling curve at the same task cost, using only method settings inside the sampled global cost range. Table~\ref{tab:matched-acc} reports the largest recovery under a $0.5\%$ validation-accuracy limit, while Table~\ref{tab:accuracy-budget-sensitivity} tests tighter $0.25\%$ and $0.1\%$ limits, where our method remains strongest in most settings. Each cell in Table~\ref{tab:accuracy-budget-sensitivity} is the largest recovery among eligible edits, and ``n/a'' indicates that a method is inapplicable or that no nontrivial evaluated edit meets the limit.

\begin{table*}[t]
\centering
\small
\begin{minipage}[t]{0.49\textwidth}
\centering
\textbf{$0.25\%$ limit}\par\smallskip
\setlength{\tabcolsep}{1.8pt}
\begin{tabular*}{\linewidth}{@{\extracolsep{\fill}}llrrrrr@{}}
\toprule
Task & Setting & global & intr. & DG & FAPM & Ours \\
\midrule
MNLI & LoRA ($r=4$)  & 1.01 & 0.52 & n/a & 0.53 & \textbf{1.07} \\
MNLI & LoRA ($r=8$)  & 0.61 & 0.43 & n/a & 0.56 & \textbf{0.73} \\
MNLI & LoRA ($r=16$) & 0.39 & 0.17 & n/a & 0.39 & \textbf{0.46} \\
MNLI & full           & \textbf{1.55} & n/a & 0.14 & 1.11 & 1.26 \\
QQP & LoRA ($r=4$)   & 1.96 & 1.57 & n/a & 1.45 & \textbf{2.65} \\
QQP & LoRA ($r=8$)   & 1.58 & 1.52 & n/a & 1.11 & \textbf{2.05} \\
QQP & LoRA ($r=16$)  & 1.50 & 1.22 & n/a & 0.49 & \textbf{1.53} \\
QQP & full            & 3.63 & n/a & 0.15 & 2.62 & \textbf{4.34} \\
SST-2 & LoRA ($r=4$) & 0.10 & 0.13 & n/a & 0.05 & \textbf{0.16} \\
SST-2 & LoRA ($r=8$) & 0.26 & 0.16 & n/a & n/a & \textbf{0.28} \\
SST-2 & LoRA ($r=16$)& 0.16 & 0.22 & n/a & n/a & \textbf{0.34} \\
SST-2 & full          & 0.74 & n/a & 0.02 & 0.69 & \textbf{0.87} \\
SNLI & LoRA ($r=4$)  & \textbf{0.66} & 0.31 & n/a & 0.32 & 0.61 \\
SNLI & LoRA ($r=8$)  & 1.51 & 0.51 & n/a & 0.68 & \textbf{1.52} \\
SNLI & LoRA ($r=16$) & 1.65 & 0.32 & n/a & 0.26 & \textbf{1.72} \\
SNLI & full           & \textbf{1.11} & n/a & 0.19 & 1.06 & 1.10 \\
\bottomrule
\end{tabular*}
\end{minipage}\hfill
\begin{minipage}[t]{0.49\textwidth}
\centering
\textbf{$0.1\%$ limit}\par\smallskip
\setlength{\tabcolsep}{1.8pt}
\begin{tabular*}{\linewidth}{@{\extracolsep{\fill}}llrrrrr@{}}
\toprule
Task & Setting & global & intr. & DG & FAPM & Ours \\
\midrule
MNLI & LoRA ($r=4$)  & 0.91 & 0.52 & n/a & 0.53 & \textbf{0.92} \\
MNLI & LoRA ($r=8$)  & 0.50 & 0.32 & n/a & n/a & \textbf{0.73} \\
MNLI & LoRA ($r=16$) & 0.28 & n/a & n/a & 0.16 & \textbf{0.37} \\
MNLI & full           & \textbf{1.31} & n/a & 0.14 & 1.11 & 1.26 \\
QQP & LoRA ($r=4$)   & 1.35 & 0.59 & n/a & 0.36 & \textbf{2.29} \\
QQP & LoRA ($r=8$)   & 0.58 & \textbf{1.07} & n/a & n/a & 0.64 \\
QQP & LoRA ($r=16$)  & 0.57 & 0.79 & n/a & 0.49 & \textbf{1.32} \\
QQP & full            & 2.18 & n/a & 0.09 & 1.75 & \textbf{4.21} \\
SST-2 & LoRA ($r=4$) & n/a & 0.07 & n/a & n/a & \textbf{0.14} \\
SST-2 & LoRA ($r=8$) & \textbf{0.07} & 0.06 & n/a & n/a & n/a \\
SST-2 & LoRA ($r=16$)& n/a & n/a & n/a & n/a & n/a \\
SST-2 & full          & 0.68 & n/a & 0.01 & 0.69 & \textbf{0.87} \\
SNLI & LoRA ($r=4$)  & \textbf{0.48} & n/a & n/a & 0.11 & 0.35 \\
SNLI & LoRA ($r=8$)  & \textbf{1.51} & 0.51 & n/a & 0.19 & 0.90 \\
SNLI & LoRA ($r=16$) & 1.28 & 0.32 & n/a & 0.04 & \textbf{1.35} \\
SNLI & full           & 0.99 & n/a & 0.19 & \textbf{1.06} & 0.78 \\
\bottomrule
\end{tabular*}
\end{minipage}
\caption{Sensitivity to tighter validation-accuracy limits.}
\label{tab:accuracy-budget-sensitivity}
\end{table*}

\stitle{Decoder edit grids}
Decoder curves use response cross-entropy as task cost and C4 negative-log-likelihood recovery as retention. Global scaling uses $s\in\{0.9,0.8,0.7,0.6,0.5\}$. Our OAD selection uses $k/Q$ values of approximately $8.3\%$, $16.7\%$, and $33.3\%$ with $s\in\{0.85,0.7,0.5\}$. LLaMA-3-8B Magicoder full fine-tuning uses rank-$1024$ directions, $k/Q\in\{0.25,0.5,0.75,1.0\}$, and $s\in\{0.85,0.7,0.6,0.5\}$. Decoder intruder-top uses $s\in\{0.9,0.8,0.7,0.5,0.3\}$ on LoRA checkpoints with detected intruders.

\stitle{Benchmark OAD-selection settings}
Table~\ref{tab:llm-benchmark-ops} lists the fixed OAD-selection settings used in the decoder benchmark comparison. The same per-update-type rules ($k/Q=1/3, s=0.85$ for LoRA and $k/Q=0.6\%, s=0.70$ for full fine-tuning) are applied to the extended decoder checkpoints in Table~\ref{tab:decoder-extended}, retracting approximately $11\%$--$15\%$ of the update Frobenius norm.

\begin{table}[t]
\centering
\small
\setlength{\tabcolsep}{3.5pt}
\begin{tabular*}{\columnwidth}{@{\extracolsep{\fill}}lllrr@{}}
\toprule
Model & Fine-tuning & SVD components & $k/Q$ & $s$ \\
\midrule
LLaMA-2-7B & LoRA ($r=16$) & all nonzero & $1/3$ & 0.85 \\
 & full & no truncation & $0.6\%$ & 0.70 \\
LLaMA-3-8B & LoRA ($r=16$) & all nonzero & $1/3$ & 0.85 \\
 & full & no truncation & $0.6\%$ & 0.70 \\
\bottomrule
\end{tabular*}
\caption{Fixed OAD-selection settings for decoder benchmarks.}
\label{tab:llm-benchmark-ops}
\end{table}

\stitle{Benchmark baseline selection}
\label{app:benchmark-baselines}
Let $\RM_{\mathrm{OAD}}$ denote the retraction produced by our OAD-selection edit. Norm-matched global scaling chooses $s\in(0,1)$ so that $\|(1-s)\DeltaM\|_F=\|\RM_{\mathrm{OAD}}\|_F$. WiSE-FT uses interpolation coefficient $0.5$ \citep{wortsman2022wiseft}. FAPM uses a pruning rate of $90\%$ for full fine-tuning and $3\%$ for LoRA \citep{huang2025fapm}. DG-hard uses its closed-form threshold and is not applicable to the exactly low-rank LoRA updates \citep{abro2026spectral}. Intruder-top retains $s=0.7$ of the largest detected intruder singular component in each matrix, equivalently retracting $30\%$ of that component.

\section{Additional Experimental Results}
\label{app:additional-results}

\subsection{Energy--FOPR Ranking Agreement Across Settings}

Table~\ref{tab:energy-g-generality} extends the comparison in Figure~\ref{fig:g-energy} to all $16$ RoBERTa settings. The top-third overlap is the fraction of directions ranked in the top third by $e_i$ that also appear in the top third by $g_i$. For LoRA, Pearson correlations range from $.176$ to $.877$, and the overlap ranges from $45.8\%$ to $65.6\%$, above the $33.3\%$ chance level in every setting. Full fine-tuning shows weaker rank agreement, with Spearman correlations between $.115$ and $.179$. These results support direction energy as an approximate ranking signal rather than an exact substitute for $g_i$. Because pretraining recovery concentrates in the highest-energy directions (Table~\ref{tab:table3-normalized}), full-spectrum rank correlation is not required for top-$k$ energy selection to outperform global scaling.

\begin{table}[t]
\centering
\small
\setlength{\tabcolsep}{2.0pt}
\begin{tabular}{llrrr}
\toprule
Task & Update & Pearson & Spearman & \shortstack{Top-$1/3$\\overlap (\%)} \\
\midrule
MNLI  & LoRA ($r=4$)  & .800 & .521 & 64.6 \\
      & LoRA ($r=8$)  & .731 & .472 & 65.1 \\
      & LoRA ($r=16$) & .877 & .399 & 65.1 \\
      & full        & .630 & .134 & 50.6 \\
\midrule
QQP   & LoRA ($r=4$)  & .555 & .349 & 56.3 \\
      & LoRA ($r=8$)  & .496 & .239 & 54.2 \\
      & LoRA ($r=16$) & .487 & .237 & 57.3 \\
      & full        & .489 & .115 & 48.3 \\
\midrule
SST-2 & LoRA ($r=4$)  & .758 & .546 & 65.6 \\
      & LoRA ($r=8$)  & .684 & .481 & 65.6 \\
      & LoRA ($r=16$) & .765 & .374 & 62.5 \\
      & full        & .693 & .159 & 50.8 \\
\midrule
SNLI  & LoRA ($r=4$)  & .743 & .426 & 55.2 \\
      & LoRA ($r=8$)  & .766 & .419 & 56.3 \\
      & LoRA ($r=16$) & .176 & .139 & 45.8 \\
      & full        & .636 & .179 & 50.6 \\
\bottomrule
\end{tabular}
\caption{Direction-energy and FOPR ranking agreement across the $16$ RoBERTa settings.}
\label{tab:energy-g-generality}
\end{table}

\subsection{Checkpoint Statistics for the Empirical Study}
\label{app:checkpoint-statistics}

Table~\ref{tab:alignment} summarizes the eight MNLI and QQP checkpoints used in Section~\ref{sec:empirical-study}. Intruders are detected using \Cref{eq:intruder} with $k=10$ and $\theta=0.5$. Acc.\ denotes validation accuracy, and $\mathcal{L}(\WM)$ is the cross-entropy on the first $20$k training examples. The two full-fine-tuned checkpoints have no detected intruders yet show the largest $F_{\mathrm{pre}}$ on their respective tasks, whereas all LoRA checkpoints contain detected intruders. On SST-2 ($r=4,8,16$), the LoRA checkpoints have $\|\DeltaM\|_F^2$ of $782.0$, $2102.3$, and $4540.5$, with $11$, $33$, and $49$ detected intruders. On SNLI ($r=4,8,16$), the corresponding values are $12{,}565.8$, $19{,}637.1$, and $35{,}055.9$, with $179$, $275$, and $413$ intruders. Across all $12$ encoder LoRA settings, using $F_{\mathrm{pre}}$ from Table~\ref{tab:table3-normalized}, intruder counts correlate strongly with update norm (Spearman $r_s=0.97$), while their partial rank correlation with forgetting after controlling for update norm is near zero ($r_s=-0.16$).

\begin{table}[t]
\centering
\small
\setlength{\tabcolsep}{2.7pt}
\begin{tabular}{@{}llrrrrr@{}}
\toprule
Task & Setting & $\|\DeltaM\|_F^2$ & \# intr. & $F_{\mathrm{pre}}(\WM)$ & Acc. & $\mathcal{L}(\WM)$ \\
\midrule
MNLI & full     & 363.3   & 0   & 2.444 & 87.7 & 0.080 \\
MNLI & LoRA ($r=4$)  & 8771.6  & 128 & 1.372 & 87.7 & 0.208 \\
MNLI & LoRA ($r=8$)  & 4033.3  & 49  & 1.108 & 87.8 & 0.198 \\
MNLI & LoRA ($r=16$) & 1739.8  & 28  & 0.910 & 88.3 & 0.206 \\
QQP  & full     & 337.2   & 0   & 5.421 & 91.5 & 0.064 \\
QQP  & LoRA ($r=4$)  & 10418.1 & 125 & 4.230 & 90.7 & 0.148 \\
QQP  & LoRA ($r=8$)  & 4511.5  & 59  & 3.028 & 91.1 & 0.133 \\
QQP  & LoRA ($r=16$) & 1828.8  & 24  & 2.866 & 90.9 & 0.144 \\
\bottomrule
\end{tabular}
\caption{Checkpoint statistics for MNLI and QQP settings. Here $F_{\mathrm{pre}}(\WM)$ is measured on the $128$-text gradient cache (Appendix~\ref{app:protocol}), whereas Tables~\ref{tab:matched-acc} and~\ref{tab:table3-normalized} report $F_{\mathrm{pre}}$ on the $512$-text evaluation cache.}
\label{tab:alignment}
\end{table}

\subsection{Norm-Matched Controls for Intruder-Top}
\label{app:intruder-norm-control}

Let $\RM_{\mathrm{intr}}$ denote the retraction produced by intruder-top at
$s=0.7$, i.e., by retracting $30\%$ of the selected component. Norm-global uses
$\RM=\alpha\DeltaM$, with one $\alpha$ chosen so
that $\|\RM\|_F=\|\RM_{\mathrm{intr}}\|_F$.  The per-matrix control instead
chooses $\alpha_m$ for each target matrix $m$ so that
$\|\alpha_m\DeltaM_m\|_F=\|(\RM_{\mathrm{intr}})_m\|_F$.  The two controls
therefore match the total or matrix-wise retraction budget while replacing
intruder selection with retraction along the full update direction.

Table~\ref{tab:intruder-norm-control} reports the resulting pretraining-loss recovery and validation accuracy.

\begin{table}[t]
\centering
\small
\setlength{\tabcolsep}{1.2pt}
\begin{tabular*}{\columnwidth}{@{\extracolsep{\fill}}llrrr@{}}
\toprule
Task & Rank & Intruder-top & Norm-global & Per-matrix \\
\midrule
MNLI & $r=4$  & 0.518 (87.590) & 0.884 (87.692) & 0.891 (87.784) \\
MNLI & $r=8$  & 0.433 (87.570) & 0.616 (87.611) & 0.582 (87.713) \\
MNLI & $r=16$ & 0.233 (87.896) & 0.502 (87.631) & 0.449 (87.896) \\
QQP & $r=4$   & 1.575 (90.416) & 2.957 (90.195) & 2.921 (90.220) \\
QQP & $r=8$   & 1.524 (90.972) & 2.155 (90.544) & 1.969 (90.683) \\
QQP & $r=16$  & 0.787 (90.821) & 1.870 (90.519) & 1.349 (90.759) \\
\bottomrule
\end{tabular*}
\caption{Norm-matched controls for Intruder-top.}
\label{tab:intruder-norm-control}
\end{table}

Both controls recover more pretraining loss than intruder-top in all six
settings.  The largest absolute validation-accuracy difference is $0.43\%$ for Norm-global and $0.29\%$ for the per-matrix control.
After fixing the retraction budget, these settings provide no evidence of a
direction-specific advantage from selecting the detected intruders.

\subsection{Full-Range Recovery Prediction}
\label{app:screening}

\begin{figure}[t]
\centering
\includegraphics[width=\columnwidth]{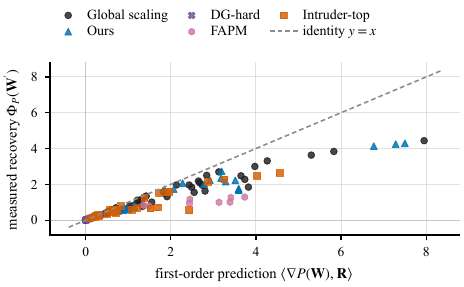}
\caption{Full-range FOPR prediction.}
\label{fig:screening-full}
\end{figure}

Figure~\ref{fig:screening-full} extends Figure~\ref{fig:screening-off} to all $147$ evaluated points, covering LoRA ($r=4,8,16$) and full fine-tuning on MNLI and QQP across five edit families. The pooled Pearson correlation between FOPR and measured recovery is $0.955$; within individual edit families, it ranges from $0.804$ to $0.994$. Thus, the association is not driven by a single task, fine-tuning method, or edit family. However, the zero-intercept slope decreases from $1.05$ in the local range to $0.624$ over the full range, and points with large predicted recovery fall below the identity line. Higher-order effects therefore reduce the realized recovery as the retraction grows. FOPR remains useful for comparing edits, but its numerical value should not be treated as an exact large-step prediction. 

\subsection{Direction-Level Intervention}
\label{app:direction-intervention}

To examine the approximation used in \Cref{sec:method}, we consider the $72$ directions above $\gamma_g$ on MNLI with LoRA ($r=4$). At $t=0.3$, their mean and maximum $p_i(t)$ are $2.24\times10^{-4}$ and $1.24\times10^{-3}$, corresponding to only $0.12\%$ and $0.64\%$ of the baseline task loss $0.193$ on the same $2000$-example subset. Thus, direction-level task costs remain small throughout this high-$g_i$ region.

Using $t=0.3$, let $S_\downarrow$ contain the over-amplified directions of Definition~\ref{def:overamplified}. For comparison, define
\[
S_\uparrow(t,\gamma'_g,\gamma'_p)
=\{i:g_i\le\gamma'_g,\ p_i(t)\ge\gamma'_p\},
\]
where $\gamma'_g$ is the median of $\{g_i\}$ and $\gamma'_p$ is the $75$th percentile of $\{p_i(t)\}$. We edit either set as $\WMN=\WM+c\sum_{i\in S}\DM_i$, with $c<0$ for reduction and $c>0$ for increase. This gives $|S_\downarrow|=30$ and $|S_\uparrow|=19$.

\begin{table}[t]
\centering
\small
\begin{tabular}{llrrr}
\toprule
Edit & Set & $c$ & \shortstack{recovery\\$\Phi_P(\WMN)$} & \shortstack{task cost\\$\Phi_{\mathcal{L}}(\WMN)$} \\
\midrule
shrink  & $S_\downarrow$ & $-0.15$ & $+0.288$ & $+0.0018$ \\
shrink  & $S_\downarrow$ & $-0.30$ & $+0.509$ & $+0.0062$ \\
increase & $S_\downarrow$ & $+0.05$ & $-0.114$ & $-0.0001$ \\
increase & $S_\downarrow$ & $+0.10$ & $-0.237$ & $+0.0000$ \\
shrink  & $S_\uparrow$   & $-0.15$ & $+0.007$ & $+0.0013$ \\
shrink  & $S_\uparrow$   & $-0.30$ & $+0.012$ & $+0.0030$ \\
increase & $S_\uparrow$   & $+0.05$ & $-0.003$ & $-0.0003$ \\
increase & $S_\uparrow$   & $+0.10$ & $-0.006$ & $-0.0006$ \\
\bottomrule
\end{tabular}
\caption{Direction-level intervention on MNLI with LoRA ($r=4$).}
\label{tab:dissociation}
\end{table}

On MNLI, shrinking $S_\downarrow$ by $30\%$ recovers $0.509$, over $42$ times the $0.012$ recovered by shrinking $S_\uparrow$, while their task costs are $0.0062$ and $0.0030$. Doubling the shrinkage of $S_\downarrow$ from $15\%$ to $30\%$ increases recovery from $0.288$ to $0.509$, but increases task cost more sharply from $0.0018$ to $0.0062$, consistent with first-order recovery and second-order task cost. Increasing $S_\downarrow$ reverses the effect and causes $0.237$ forgetting, whereas changing $S_\uparrow$ has little effect in either direction. The same separation appears on QQP, where shrinking $S_\downarrow$ recovers $1.50$, while shrinking $S_\uparrow$ increases pretraining loss by $0.116$. These interventions show that the high-$g_i$, low-$p_i(t)$ directions directly control forgetting rather than merely correlate with it.

\subsection{Additional Decoder Results}

\begin{figure*}[t]
\centering
\includegraphics[width=0.9\textwidth]{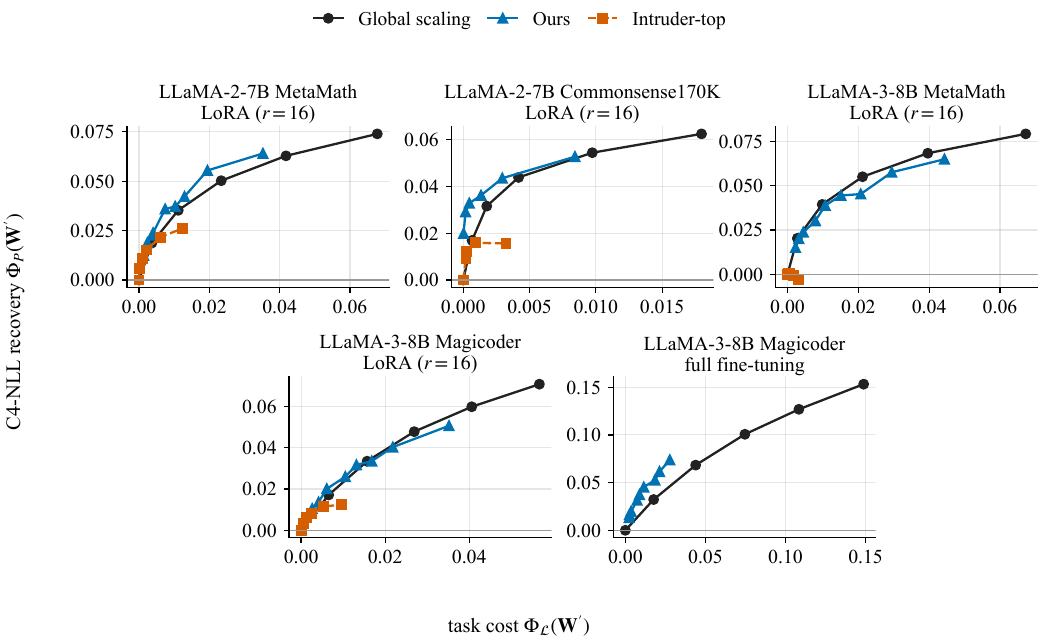}
\caption{Recovery--cost frontiers for five LLaMA checkpoints.}
\label{fig:llm-frontier}
\end{figure*}

Figure~\ref{fig:llm-frontier} reports recovery--cost frontiers for five LLaMA checkpoints. The horizontal axis is response-cross-entropy task cost, and the vertical axis is C4 negative-log-likelihood recovery. Each marker is one evaluated edit setting; the blue line connects the best measured OAD-selection recovery at increasing task costs.

Table~\ref{tab:decoder-inventory} summarizes all nine LLaMA decoder checkpoints, where forgetting is the increase in C4 mean negative log-likelihood and is compared only within a model family. Table~\ref{tab:decoder-extended} reports benchmark results across all nine checkpoints, adding TriviaQA and code-generation benchmarks (HumanEval and MBPP) where evaluated. Across all five extended checkpoints, the fixed OAD-selection rule improves four-benchmark retention, TriviaQA, and GSM8K over every tuned model and keeps code-generation accuracy similar on the Magicoder checkpoints.

\begin{table*}[t]
\centering
\small
\setlength{\tabcolsep}{3pt}
\begin{tabular}{lllrrr}
\toprule
Model & Task & Fine-tuning & Forgetting & $\|\DeltaM\|_F$ & Intruders \\
\midrule
LLaMA-2-7B & MetaMath & LoRA ($r=16$) & 0.101 & 117.1 & 204 \\
LLaMA-2-7B & MetaMath & full        & 0.629 & 61.4 & 0 \\
LLaMA-2-7B & Magicoder & full        & 1.641 & 297.7 & 23 \\
LLaMA-2-7B & Commonsense170K & LoRA ($r=16$) & 0.083 & 122.9 & 232 \\
LLaMA-3-8B & MetaMath & LoRA ($r=16$) & 0.102 & 36.3 & 14 \\
LLaMA-3-8B & MetaMath & LoRA ($r=64$) & 0.071 & 27.5 & 0 \\
LLaMA-3-8B & MetaMath & full        & 2.155 & 104.8 & 1 \\
LLaMA-3-8B & Magicoder & LoRA ($r=16$) & 0.098 & 56.8 & 80 \\
LLaMA-3-8B & Magicoder & full        & 0.211 & 26.0 & 0 \\
\bottomrule
\end{tabular}
\caption{LLaMA decoder checkpoint statistics.}
\label{tab:decoder-inventory}
\end{table*}

\begin{table*}[t]
\centering
\footnotesize
\setlength{\tabcolsep}{1.8pt}
\begin{tabular*}{\textwidth}{@{\extracolsep{\fill}}lllrrrrr@{}}
\toprule
Model & Task (FT) & Mode & GSM8K & Ret. & TriviaQA & HumanEval & MBPP \\
\midrule
LLaMA-2-7B & MetaMath ($r=16$) & G / O & 52.1 / 52.4 & 58.2 / 58.0 & 26.2 / 25.0 & --- & --- \\
LLaMA-2-7B & MetaMath (full)   & G / O & 63.5 / 65.1 & 56.9 / 56.9 &  5.8 /  5.2 & --- & --- \\
LLaMA-3-8B & MetaMath ($r=16$) & G / O & 74.5 / 74.1 & 66.5 / 66.5 & 47.5 / 47.1 & --- & --- \\
LLaMA-3-8B & MetaMath (full)   & G / O & 76.9 / 78.9 & 64.5 / 64.5 & 53.2 / 53.9 & --- & --- \\
\midrule
LLaMA-3-8B & MetaMath ($r=64$) & T / G / O & 74.2 / 75.1 / 75.4 & 66.3 / 66.8 / 66.8 & 49.0 / 51.9 / 51.6 & 41.5 / 40.9 / 40.2 & --- \\
LLaMA-2-7B & CS170K ($r=16$) & T / G / O & 2.4 / 3.9 / 2.9 & 58.7 / 59.5 / 59.3 & 44.1 / 53.2 / 51.7 & 0.0 / 0.0 / 0.0 & --- \\
LLaMA-3-8B & Magicoder ($r=16$) & T / G / O & 49.2 / 51.0 / 50.7 & 67.8 / 68.1 / 67.9 & 35.7 / 39.4 / 39.9 & 48.8 / 48.8 / 51.8 & 51.4 / 52.8 / 53.2 \\
LLaMA-2-7B & Magicoder (full)  & T / G / O & 5.4 / 5.7 / 5.8 & 47.4 / 49.3 / 48.3 & 5.6 / 6.5 / 6.0 & 9.1 / 9.1 / 8.5 & --- / 27.6 / 27.0 \\
LLaMA-3-8B & Magicoder (full)  & T / G / O & 41.3 / 42.9 / 43.2 & 67.7 / 68.2 / 68.0 & 30.5 / 35.3 / 38.7 & 64.6 / 63.4 / 63.4 & 47.4 / 48.4 / 48.6 \\
\bottomrule
\end{tabular*}
\caption{Extended decoder evaluation across all nine LLaMA checkpoints comparing tuned models (T), norm-matched global scaling (G), and energy-based OAD selection (O). CS170K = Commonsense170K; Ret.\ = 4-benchmark retention mean. Values are accuracies / pass@1 (\%); ``---'' denotes metrics not evaluated for that model.}
\label{tab:decoder-extended}
\end{table*}

\subsection{Update Content of Tuned Singular Directions}
\label{app:decomposition}

For each tuned singular direction, we define its update share as $|\uvec_i'^{\top}\DeltaM\vvec_i'|/(|\uvec_i'^{\top}\WMO\vvec_i'|+|\uvec_i'^{\top}\DeltaM\vvec_i'|)$.

\begin{figure*}[t]
\centering
\includegraphics[width=0.96\textwidth]{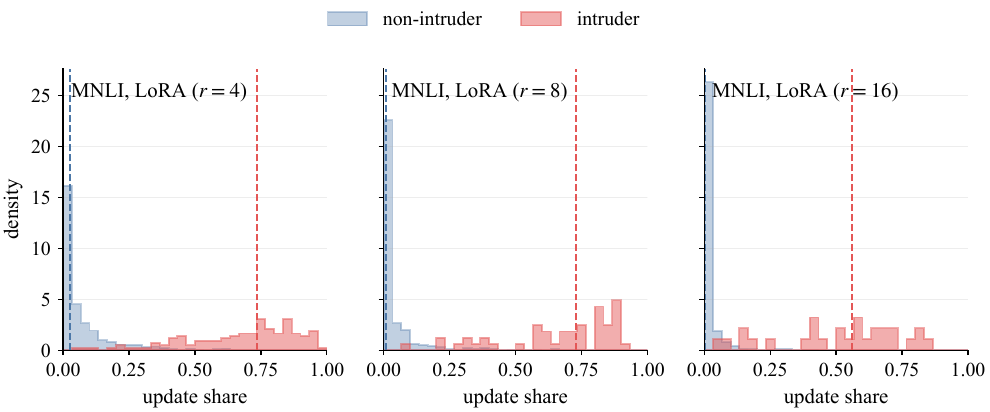}
\caption{Update shares of tuned singular directions on MNLI.}
\label{fig:update-share}
\end{figure*}

Figure~\ref{fig:update-share} compares the update shares of intruder and non-intruder directions on MNLI. Across LoRA ranks $4$, $8$, and $16$, the median shares of intruders are $0.73$, $0.73$, and $0.56$, compared with $0.03$, $0.01$, and $0.005$ for non-intruders. The median separation therefore grows from about $24\times$ to $73\times$ and $112\times$ as the rank increases. This confirms that the intruder criterion identifies tuned singular directions dominated by the fine-tuning update. However, a large update share does not imply high pretraining recovery or low task cost. Together with the norm-matched controls in Table~\ref{tab:intruder-norm-control}, this explains why detected intruders need not be the most effective directions to retract.

\subsection{Direction-Selection Ablation and Matched-Recovery Probes}
\label{app:selection-ablations}

Table~\ref{tab:selection-ablation} compares four direction-selection rules on the same $21$-point $(k,s)$ grid across all $16$ RoBERTa settings: highest energy ($e_i$), highest FOPR ($g_i$), a fixed random permutation per setting (Rand.), and lowest energy (Bot.-$e_i$). Mean matched-cost advantages over global scaling are normalized by each checkpoint's initial forgetting $F_{\mathrm{pre}}$ on the $512$-text evaluation cache. Both highest-energy and highest-FOPR selection outperform global scaling in all $16$ settings, while random and lowest-energy subsets fall below it on average (Table~\ref{tab:selection-ablation}). Under the $0.5\%$ accuracy limit, QQP full has no eligible top-$g_i$ point; across the remaining $15$ settings, energy-based selection attains $98.8\%$ of the recovery achieved by FOPR-based selection.

\begin{table}[htbp]
\centering
\footnotesize
\setlength{\tabcolsep}{2.0pt}
\begin{tabular*}{\columnwidth}{@{\extracolsep{\fill}}llrrrr@{}}
\toprule
Task & Setting & Top-$e_i$ & Top-$g_i$ & Rand. & Bot.-$e_i$ \\
\midrule
MNLI & LoRA ($r=4$)  & $+9.40$ & $+11.77$ & $-6.13$ & $-4.66$ \\
MNLI & LoRA ($r=8$)  & $+9.46$ & $+11.14$ & $-5.75$ & $-4.01$ \\
MNLI & LoRA ($r=16$) & $+4.89$ & $+6.87$  & $-1.08$ & $-1.81$ \\
MNLI & full          & $+4.75$ & $+7.08$  & $-6.37$ & $-2.86$ \\
QQP  & LoRA ($r=4$)  & $+6.38$ & $+14.42$ & $-7.31$ & $-3.23$ \\
QQP  & LoRA ($r=8$)  & $+5.55$ & $+14.89$ & $-0.87$ & $-2.04$ \\
QQP  & LoRA ($r=16$) & $+2.87$ & $+7.37$  & $+1.04$ & $-2.43$ \\
QQP  & full          & $+7.90$ & $+0.87$  & $+2.00$ & $-2.73$ \\
SST-2 & LoRA ($r=4$) & $+4.73$ & $+4.46$  & $-3.63$ & $-1.48$ \\
SST-2 & LoRA ($r=8$) & $+8.34$ & $+7.10$  & $-6.41$ & $-5.32$ \\
SST-2 & LoRA ($r=16$)& $+7.21$ & $+12.31$ & $-4.28$ & $-1.61$ \\
SST-2 & full         & $+4.66$ & $+4.51$  & $+0.91$ & $-3.23$ \\
SNLI & LoRA ($r=4$)  & $+7.21$ & $+27.19$ & $-4.90$ & $-6.62$ \\
SNLI & LoRA ($r=8$)  & $+9.69$ & $+20.56$ & $-2.34$ & $-4.97$ \\
SNLI & LoRA ($r=16$) & $+3.31$ & $+8.49$  & $-2.41$ & $-1.75$ \\
SNLI & full          & $+5.82$ & $+9.38$  & $-12.84$& $-3.17$ \\
\midrule
\multicolumn{2}{l}{Wins over global} & 16/16 & 16/16 & 3/16 & 0/16 \\
\multicolumn{2}{l}{Mean (\% $F_{\mathrm{pre}}$)} & $+6.38$ & $+10.53$ & $-3.77$ & $-3.24$ \\
\bottomrule
\end{tabular*}
\caption{Direction-selection ablation on the same $21$-point grid: mean matched-cost advantage over global scaling (\% $F_{\mathrm{pre}}$).}
\label{tab:selection-ablation}
\end{table}

Table~\ref{tab:matched-recovery-probes} tests the matched-recovery scaling in \cref{eq:cost-vs-recovery} at small steps $t\in\{0.05, 0.10, 0.15\}$ on six checkpoints spanning LoRA ($r=4,8,16$) and full fine-tuning on MNLI, QQP, and SNLI. At matched pretraining recovery interpolated along the global-scaling path, retracting the highest-energy third lowers task cost in every test. Retracting the lowest-energy third has the opposite effect, raising task cost in all $18$ tests.

\begin{table}[htbp]
\centering
\small
\setlength{\tabcolsep}{2.5pt}
\begin{tabular*}{\columnwidth}{@{\extracolsep{\fill}}llrrr@{}}
\toprule
Checkpoint & Regime & $t=0.05$ & $t=0.10$ & $t=0.15$ \\
\midrule
MNLI ($r=4$)  & LoRA & $-30.4\%$ & $-28.7\%$ & $-24.2\%$ \\
QQP ($r=8$)   & LoRA & $-19.8\%$ & $-19.4\%$ & $-18.6\%$ \\
SNLI ($r=16$) & LoRA & $-45.1\%$ & $-35.3\%$ & $-27.0\%$ \\
\midrule
MNLI full     & Full & $-53.5\%$ & $-46.1\%$ & $-39.1\%$ \\
QQP full      & Full & $-42.6\%$ & $-37.8\%$ & $-33.7\%$ \\
SNLI full     & Full & $-63.9\%$ & $-52.7\%$ & $-42.7\%$ \\
\bottomrule
\end{tabular*}
\caption{Relative change in task cost for top-energy-third retraction versus global scaling at matched pretraining recovery. Top-energy retraction lowers task cost in all $18$ tests, while lowest-energy retraction raises it in every test.}
\label{tab:matched-recovery-probes}
\end{table}

\subsection{Local Loss Geometry on SNLI and SST-2}

Table~\ref{tab:snli-sst2-geometry} verifies Conditions 1 and 2 on all eight SNLI and SST-2 checkpoints using the same $0\le t\le0.3$ quadratic fits $at+bt^2$ as in Section~\ref{sec:rq1}. Here $b_{\mathcal{L}}$ is the fitted quadratic task-cost coefficient, and $R^2_{\mathcal{L}}$ and $R^2_P$ are the coefficients of determination for the task-cost and pretraining-recovery fits. All eight checkpoints exhibit positive pretraining slopes, small task-gradient projections, and positive task curvature ($R^2_{\mathcal{L}}\ge0.994$, $R^2_P\ge0.998$).

\begin{table}[htbp]
\centering
\small
\setlength{\tabcolsep}{1.8pt}
\begin{tabular*}{\columnwidth}{@{\extracolsep{\fill}}llrrrrr@{}}
\toprule
Task & Setting & $\langle\nabla P,\DeltaM\rangle$ & $\frac{|\langle\nabla\mathcal{L},\DeltaM\rangle|}{\langle\nabla P,\DeltaM\rangle}$ & $b_{\mathcal{L}}$ & $R^2_{\mathcal{L}}$ & $R^2_P$ \\
\midrule
SNLI & LoRA ($r=4$)  & 5.54 & 0.17\% & 0.237 & .999 & 1.000 \\
SNLI & LoRA ($r=8$)  & 7.22 & 0.39\% & 0.263 & 1.000 & 1.000 \\
SNLI & LoRA ($r=16$) & 3.83 & 0.53\% & 0.207 & 1.000 & 1.000 \\
SNLI & full          & 8.16 & 0.67\% & 0.537 & .999 & .998 \\
SST-2 & LoRA ($r=4$)  & 0.71 & 3.56\% & 0.252 & .998 & 1.000 \\
SST-2 & LoRA ($r=8$)  & 1.38 & 0.53\% & 0.190 & .997 & 1.000 \\
SST-2 & LoRA ($r=16$) & 3.01 & 0.65\% & 0.140 & .999 & 1.000 \\
SST-2 & full          & 4.63 & 0.46\% & 0.451 & .994 & .999 \\
\bottomrule
\end{tabular*}
\caption{Local loss-geometry verification on all eight SNLI and SST-2 checkpoints ($0\le t\le0.3$ quadratic fits).}
\label{tab:snli-sst2-geometry}
\end{table}

\subsection{Normalized Recoveries and Multi-Seed Stability}
\label{app:multiseed}

Table~\ref{tab:table3-normalized} reports tuned validation accuracies, initial forgetting $F_{\mathrm{pre}}$ on the $512$-text cache, the recoveries from Table~\ref{tab:matched-acc} as shares of $F_{\mathrm{pre}}$, and the top-energy-third share of total first-order recovery $G_S/G_{\mathrm{all}}$, where $G_{\mathrm{all}}=\sum_{i=1}^Q g_i$. It also lists the mean matched-cost validation-accuracy gap $D=\mathrm{Acc}_{\mathrm{global}}-\mathrm{Acc}_{\mathrm{OAD}}$ in percentage points, averaged over eligible OAD-selection points against linearly interpolated global scaling at the same task cost. A positive $D$ means global scaling retains higher validation accuracy at the same task cost. Because $D$ is positive across all four SNLI settings, global scaling keeps slightly more edits within the $0.5\%$ accuracy limit on SNLI even though OAD selection leads at matched task cost.

Table~\ref{tab:multiseed} evaluates multi-seed stability across $11$ encoder settings: all four settings on MNLI and SNLI, plus the three LoRA settings on QQP. Each setting uses seeds $42$--$44$, except QQP LoRA ($r=4$) with seeds $42$ and $44$, for $32$ runs in total. OAD selection has a positive mean matched-cost advantage over global scaling in all $32$ runs. Under the $0.5\%$ accuracy limit, it matches or exceeds global scaling in $17$ of $20$ runs on MNLI and QQP, while SNLI reflects the same validation-accuracy offset seen in Table~\ref{tab:table3-normalized}.

\begin{table*}[t]
\centering
\small
\setlength{\tabcolsep}{3.0pt}
\begin{tabular*}{0.96\textwidth}{@{\extracolsep{\fill}}llrrrrrr@{}}
\toprule
Task & Setting & Tuned Acc. (\%) & $F_{\mathrm{pre}}$ & global (\% $F_{\mathrm{pre}}$) & Ours (\% $F_{\mathrm{pre}}$) & Top-$1/3$ $G_S/G_{\mathrm{all}}$ & $D$ (pp) \\
\midrule
MNLI & LoRA ($r=4$)  & 87.66 & 1.316 & 76.50\% & 81.41\% & 72.9\% & $+0.037$ \\
MNLI & LoRA ($r=8$)  & 87.76 & 1.023 & 75.21\% & 77.05\% & 85.9\% & $-0.013$ \\
MNLI & LoRA ($r=16$) & 88.27 & 0.853 & 45.84\% & 63.43\% & 94.2\% & $-0.056$ \\
MNLI & full          & 87.67 & 2.240 & 69.23\% & 74.46\% & 96.8\% & $-0.179$ \\
QQP  & LoRA ($r=4$)  & 90.67 & 4.198 & 70.35\% & 73.34\% & 74.9\% & $-0.004$ \\
QQP  & LoRA ($r=8$)  & 91.09 & 2.992 & 65.66\% & 76.93\% & 87.2\% & $-0.032$ \\
QQP  & LoRA ($r=16$) & 90.88 & 2.772 & 66.23\% & 77.88\% & 94.1\% & $-0.067$ \\
QQP  & full          & 91.47 & 5.218 & 78.63\% & 92.97\% & 96.6\% & $-0.324$ \\
SST-2 & LoRA ($r=4$) & 94.50 & 0.293 & 49.95\% & 67.25\% & 93.2\% & $+0.008$ \\
SST-2 & LoRA ($r=8$) & 94.84 & 0.495 & 52.87\% & 57.21\% & 93.2\% & $+0.203$ \\
SST-2 & LoRA ($r=16$)& 95.41 & 1.120 & 38.00\% & 72.52\% & 91.8\% & $-0.095$ \\
SST-2 & full         & 94.50 & 1.033 & 80.87\% & 86.34\% & 98.9\% & $+0.034$ \\
SNLI & LoRA ($r=4$)  & 91.66 & 1.354 & 69.56\% & 58.48\% & 64.5\% & $+0.184$ \\
SNLI & LoRA ($r=8$)  & 91.72 & 2.356 & 72.70\% & 74.91\% & 72.5\% & $+0.140$ \\
SNLI & LoRA ($r=16$) & 91.18 & 6.977 & 37.09\% & 31.36\% & 74.2\% & $+0.037$ \\
SNLI & full          & 91.85 & 1.592 & 75.58\% & 71.69\% & 94.4\% & $+0.053$ \\
\bottomrule
\end{tabular*}
\caption{Tuned validation accuracies, initial forgetting $F_{\mathrm{pre}}$ ($512$-text evaluation cache), normalized recoveries from Table~\ref{tab:matched-acc}, top-third FOPR share $G_S/G_{\mathrm{all}}$, and mean matched-cost validation-accuracy gap $D=\mathrm{Acc}_{\mathrm{global}}-\mathrm{Acc}_{\mathrm{OAD}}$ in percentage points (pp) across all $16$ RoBERTa settings.}
\label{tab:table3-normalized}
\end{table*}

\begin{table}[htbp]
\centering
\small
\setlength{\tabcolsep}{1.8pt}
\begin{tabular*}{\columnwidth}{@{\extracolsep{\fill}}llrrrr@{}}
\toprule
Task & Setting & Seeds & \shortstack{Cost\\wins} & \shortstack{Mean adv. $\pm$ SD\\(\% $F_{\mathrm{pre}}$)} & \shortstack{Acc. budget\\wins} \\
\midrule
MNLI & LoRA ($r=4$)  & 3 & 3/3 & $+8.32 \pm 0.98$ & 2/3 \\
MNLI & LoRA ($r=8$)  & 3 & 3/3 & $+7.78 \pm 2.11$ & 3/3 \\
MNLI & LoRA ($r=16$) & 3 & 3/3 & $+4.12 \pm 0.71$ & 3/3 \\
MNLI & full          & 3 & 3/3 & $+5.17 \pm 0.89$ & 1/3 \\
SNLI & LoRA ($r=4$)  & 3 & 3/3 & $+8.33 \pm 1.74$ & 0/3 \\
SNLI & LoRA ($r=8$)  & 3 & 3/3 & $+10.76 \pm 1.28$ & 2/3 \\
SNLI & LoRA ($r=16$) & 3 & 3/3 & $+5.79 \pm 3.07$ & 0/3 \\
SNLI & full          & 3 & 3/3 & $+7.09 \pm 1.63$ & 1/3 \\
QQP  & LoRA ($r=4$)  & 2 & 2/2 & $+5.45^\dagger$  & 2/2 \\
QQP  & LoRA ($r=8$)  & 3 & 3/3 & $+5.07 \pm 1.33$ & 3/3 \\
QQP  & LoRA ($r=16$) & 3 & 3/3 & $+3.67 \pm 0.70$ & 3/3 \\
\bottomrule
\end{tabular*}
\caption{Multi-seed stability across $11$ encoder settings ($32$ runs over seeds $42$--$44$). Cost wins count runs with positive mean matched-cost advantage over global scaling; Acc.\ budget wins count runs matching or exceeding global scaling under the $0.5\%$ accuracy limit. $^\dagger$QQP LoRA ($r=4$) uses two seeds ($42,44$) with advantages $+6.38\%$ and $+4.52\%$.}
\label{tab:multiseed}
\end{table}

\section{Theoretical Analysis}

\subsection{Taylor Expansions for Post-Hoc Retraction}
\label{app:taylor-expansions}

For a retraction $\RM$, define the scalar paths
\[
f_P(\lambda)=P(\WM-\lambda\RM),
\qquad
f_{\mathcal{L}}(\lambda)=\mathcal{L}(\WM-\lambda\RM).
\]
By the chain rule, their first and second derivatives are
\begin{align}
f_P'(\lambda)
&=-\langle\nabla P(\WM-\lambda\RM),\RM\rangle,\notag\\
f_P''(\lambda)
&=\langle\RM,H_P(\WM-\lambda\RM)[\RM]\rangle,\\
f_{\mathcal{L}}'(\lambda)
&=-\langle\nabla\mathcal{L}(\WM-\lambda\RM),\RM\rangle,\notag\\
f_{\mathcal{L}}''(\lambda)
&=\langle\RM,H_{\mathcal{L}}(\WM-\lambda\RM)[\RM]\rangle.
\end{align}
Evaluating at $\lambda=0$ and applying the scalar second-order Taylor expansion from $\lambda=0$ to $\lambda=1$ gives
\begin{align}
P(\WM-\RM)
&=
P(\WM)
-\langle\nabla P(\WM),\RM\rangle \notag\\
&\quad+\tfrac12\langle\RM,H_P(\WM)[\RM]\rangle
+o(\|\RM\|_F^2),\\
\mathcal{L}(\WM-\RM)
&=
\mathcal{L}(\WM)
-\langle\nabla\mathcal{L}(\WM),\RM\rangle \notag\\
&\quad+\tfrac12\langle\RM,H_{\mathcal{L}}(\WM)[\RM]\rangle
+o(\|\RM\|_F^2).
\end{align}
Finally, the definitions in \Cref{eq:edit-metrics} use opposite subtraction orders:
\begin{align*}
\Phi_P(\WM-\RM)
&=P(\WM)-P(\WM-\RM),\\
\Phi_{\mathcal{L}}(\WM-\RM)
&=\mathcal{L}(\WM-\RM)-\mathcal{L}(\WM).
\end{align*}
Substituting the two expansions therefore gives \Cref{eq:P-expansion,eq:T-expansion}, including their opposite signs.

For global scaling, $\RM=t\DeltaM$. The two expansions specialize to
\begin{align}
\Phi_P(\WM-t\DeltaM)
&=t\langle\nabla P(\WM),\DeltaM\rangle\notag\\
&\quad-\tfrac12t^2\langle\DeltaM,H_P(\WM)[\DeltaM]\rangle+o(t^2),\\
\Phi_{\mathcal{L}}(\WM-t\DeltaM)
&=-t\langle\nabla\mathcal{L}(\WM),\DeltaM\rangle\notag\\
&\quad+\tfrac12t^2\langle\DeltaM,H_{\mathcal{L}}(\WM)[\DeltaM]\rangle+o(t^2).
\end{align}
Thus, a positive pretraining-gradient projection gives linear recovery for small $t$. When the task-gradient projection is near zero and the task curvature is positive, the task cost has a small linear component and is governed locally by the positive quadratic term. 
\Cref{sec:rq1} and Table~\ref{tab:snli-sst2-geometry} report empirical evidence consistent with these conditions across encoder checkpoints.

\subsection{Derivation of the Recovery Decomposition}
\label{app:derivations}

We assume that $P$ is twice continuously differentiable on the segment from $\WMO$ to $\WM$ and use the blockwise Frobenius inner product defined in \Cref{sec:analysis}. Define the vector-valued path
\[
q(u)=\nabla P(\WMO+u\DeltaM),\qquad 0\le u\le1.
\]
Since $\WM=\WMO+\DeltaM$, its endpoints are $q(0)=\nabla P(\WMO)$ and $q(1)=\nabla P(\WM)$. The chain rule gives the Hessian--vector product
\[
q'(u)=H_P(\WMO+u\DeltaM)[\DeltaM].
\]
Integrating this derivative along the path yields
\begin{align}
\nabla P(\WM)-\nabla P(\WMO)
&=\int_0^1H_P(\WMO+u\DeltaM)[\DeltaM]\,\mathrm{d}u\notag\\
&=\bar H_P[\DeltaM],
\end{align}
where
\[
\bar H_P=\int_0^1H_P(\WMO+u\DeltaM)\,\mathrm{d}u
\]
is the average pretraining Hessian along the segment.

Taking the inner product with $\DM_i$ and using $\DeltaM=\sum_j\DM_j$ gives
\begin{align}
g_i
&=\langle\nabla P(\WM),\DM_i\rangle\notag\\
&=\langle\nabla P(\WMO),\DM_i\rangle
+\sum_j\langle\DM_i,\bar H_P[\DM_j]\rangle\notag\\
&=\langle\nabla P(\WMO),\DM_i\rangle
+\langle\DM_i,\bar H_P[\DM_i]\rangle\notag\\
&\quad
+\sum_{j\ne i}\langle\DM_i,\bar H_P[\DM_j]\rangle.
\end{align}
For $\DM_i=\tau_i\uvec_i\vvec_i^\top$ with unit singular vectors,
\[
e_i=\|\DM_i\|_F^2
=\tau_i^2\|\uvec_i\|_2^2\|\vvec_i\|_2^2
=\tau_i^2.
\]
Writing $\widehat{\DM}_i=\DM_i/\tau_i$ therefore gives
\[
\langle\DM_i,\bar H_P[\DM_i]\rangle
=e_i\langle\widehat{\DM}_i,
\bar H_P[\widehat{\DM}_i]\rangle.
\]
Substitution proves \Cref{eq:g-decomposition}.

Let $A_i=\langle\nabla P(\WMO),\DM_i\rangle$, and let $A=(A_i)$ and $g=(g_i)$. Table~\ref{tab:base-gradient-ratio} reports $\|A\|_2/\|g\|_2$ across the $16$ RoBERTa settings. Its median is $0.071$, with a range of $0.018$--$0.199$, so the base-gradient term is relatively small but not uniformly negligible.

\begin{table}[t]
\centering
\small
\setlength{\tabcolsep}{2.0pt}
\begin{tabular}{lrrrr}
\toprule
Task & LoRA ($r=4$) & LoRA ($r=8$) & LoRA ($r=16$) & full \\
\midrule
MNLI  & .062 & .072 & .124 & .035 \\
QQP   & .018 & .018 & .019 & .025 \\
SST-2 & .199 & .168 & .090 & .031 \\
SNLI  & .082 & .100 & .127 & .070 \\
\bottomrule
\end{tabular}
\caption{Relative magnitude $\|A\|_2/\|g\|_2$ of the base-gradient term.}
\label{tab:base-gradient-ratio}
\end{table}

The SVD directions are orthogonal under the blockwise Frobenius inner product, but this does not imply orthogonality under the Hessian metric:
\[
\langle\DM_i,\DM_j\rangle=0
\not\Rightarrow
\langle\DM_i,\bar H_P[\DM_j]\rangle=0.
\]
Exact direction-wise separation of the self-curvature and cross-direction terms requires repeated Hessian--vector products over the full direction basis and is computationally prohibitive. We therefore do not assume that the cross-direction term is negligible. The decomposition motivates $e_i$ only as a weight-only ranking heuristic, whose agreement with $g_i$ is evaluated directly in Table~\ref{tab:energy-g-generality}.

\subsection{Task Cost vs.\ Recovery and LoRA Factor Stationarity}
\label{app:cost-vs-recovery}

For any direction subset $S\subseteq[Q]$, let $\DM_S=\sum_{i\in S}\DM_i$ and define the step-size curves $R_S(t)=\Phi_P(\WM-t\DM_S)$ and $\tilde{C}_S(t)=\Phi_{\mathcal{L}}(\WM-t\DM_S)$. By \Cref{eq:P-expansion,eq:T-expansion},
\begin{align*}
R_S(t)&=G_S t-\tfrac12\kappa_{P,S}t^2+o(t^2),\\
\tilde{C}_S(t)&=a_S t+\tfrac12\kappa_{\mathcal{L},S}t^2+o(t^2),
\end{align*}
where $G_S=\langle\nabla P(\WM),\DM_S\rangle$, $a_S=-\langle\nabla\mathcal{L}(\WM),\DM_S\rangle$, $\kappa_{P,S}=\langle\DM_S,H_P(\WM)[\DM_S]\rangle$, and $\kappa_{\mathcal{L},S}=\langle\DM_S,H_{\mathcal{L}}(\WM)[\DM_S]\rangle$. When $G_S>0$ and $R_S,\tilde{C}_S$ are locally twice continuously differentiable, inverting $R_S(t)=\rho$ near $t=0$ gives
\[
t_S(\rho)=\frac{\rho}{G_S}+\frac{\kappa_{P,S}}{2G_S^3}\rho^2+o(\rho^2).
\]
Substituting $t_S(\rho)$ into $\tilde{C}_S(t)$ yields the task cost as a function of pretraining recovery $\rho$, $C_S(\rho)=\tilde{C}_S(t_S(\rho))$:
\begin{equation}
C_S(\rho)=\frac{a_S}{G_S}\,\rho+\frac12\!\left(\frac{\kappa_{\mathcal{L},S}}{G_S^2}+\frac{a_S\kappa_{P,S}}{G_S^3}\right)\!\rho^2+o(\rho^2).
\label{eq:cost-vs-recovery}
\end{equation}

For full fine-tuning, full-model stationarity ($\nabla_{\WM}\mathcal{L}(\WM)=0$) immediately implies $a_S=0$ for every subset $S$. For a LoRA target matrix $\ell\in\mathcal{M}$ with $\DeltaM_\ell=c_\ell\BM_\ell\AM_\ell$ ($c_\ell=\alpha/r$), let $S_\ell\subseteq[q_\ell]$ be the subset of directions selected in matrix $\ell$, so $(\DM_S)_\ell=\sum_{i\in S_\ell}\DM_{\ell i}$ in the notation of \Cref{eq:update-svd}. The chain rule gives $\nabla_{\BM_\ell}\mathcal{L}(\WM)=c_\ell\,\nabla_{\WM_\ell}\mathcal{L}(\WM)\AM_\ell^\top$. Letting $\PM_{S_\ell}=\sum_{i\in S_\ell}\uvec_{\ell i}\uvec_{\ell i}^\top$ denote the projection onto the left singular vectors in $S_\ell$, SVD orthogonality gives $\PM_{S_\ell}\DeltaM_\ell=(\DM_S)_\ell$, so
\begin{align*}
\langle\nabla_{\BM_\ell}\mathcal{L}(\WM),\PM_{S_\ell}\BM_\ell\rangle
&=\operatorname{tr}\!\bigl(c_\ell\AM_\ell\nabla_{\WM_\ell}\mathcal{L}(\WM)^\top\PM_{S_\ell}\BM_\ell\bigr)\\
&=\langle\nabla_{\WM_\ell}\mathcal{L}(\WM),\PM_{S_\ell}(c_\ell\BM_\ell\AM_\ell)\rangle\\
&=\langle\nabla_{\WM_\ell}\mathcal{L}(\WM),(\DM_S)_\ell\rangle.
\end{align*}
Summing across $\ell\in\mathcal{M}$ yields $\langle\nabla_{\WM}\mathcal{L}(\WM),\DM_S\rangle=\sum_{\ell\in\mathcal{M}}\langle\nabla_{\BM_\ell}\mathcal{L}(\WM),\PM_{S_\ell}\BM_\ell\rangle$. Thus, at LoRA factor stationarity ($\nabla_{\BM_\ell}\mathcal{L}(\WM)=0$ for all $\ell\in\mathcal{M}$), $a_S=0$ holds for every SVD subset $S$, reducing \Cref{eq:cost-vs-recovery} to $C_S(\rho)=\tfrac12(\kappa_{\mathcal{L},S}/G_S^2)\rho^2+o(\rho^2)$.